%% file: X_Main.tex
\documentclass[10pt,twocolumn,letterpaper]{article}

\usepackage[pagenumbers]{cvpr} 

\input{preamble}

\definecolor{cvprblue}{rgb}{0.21,0.49,0.74}
\usepackage{xr}
\usepackage{xr-hyper}
\usepackage[pagebackref,breaklinks,colorlinks,allcolors=cvprblue]{hyperref}

\myexternaldocument{Supp}

\def\confName{CVPR}
\def\confYear{2027}

\title{\ourtitle}

\author{\authorsinp
}

\begin{document}

\input{sec/0_teaser_sec}

\input{sec/0_abstract}

\input{sec/1_intro}
\input{sec/2_related}

\input{sec/3_preliminaries}

\input{sec/4_method}
\input{sec/5_experiments}

\input{sec/6_conclusion}

\input{sec/7_statements}

{
    \small
    \bibliographystyle{ieeenat_fullname}
    \bibliography{main}
}


\end{document}


\beginsupplement
\appendix
\onecolumn
\setcounter{page}{1}
\maketitle

\input{sec/X0_app_techincal_details}
\clearpage
\input{sec/X1_app_qualitative_res}

\clearpage
\input{sec/X2_app_more_results}
\clearpage

\input{sec/X3_app_limitations}

\clearpage

{
    \small
    \bibliographystyle{ieeenat_fullname}
    \bibliography{main}
}

%% file: preamble.tex
\definecolor{combinedBest}{RGB}{204,235,210}
\definecolor{combinedSecond}{RGB}{233,246,235}

\def\ourtitle{Inspiration Sliders: Exploring Inspiration with Training-Free Image Editing}
\def\oursubspace{SI Plane\xspace}
\def\oursubspacefull{Scale-Influence Plane\xspace}
\def\ourname{Inspiration Sliders\xspace}

\def\authorsinp{
Hila Manor\textsuperscript{*} \qquad 
Matan Kleiner\textsuperscript{*} \qquad 
Tomer Michaeli\\
Technion -- Israel Institute of Technology\\
{\tt\small \{hila.manor@campus,matankleiner@campus,tomer.m@ee\}.technion.ac.il}
}

\input{math_commands}

\usepackage{makecell}
\usepackage{multirow}

\makeatletter
\DeclareRobustCommand\onedot{\futurelet\@let@token\@onedot}
\def\@onedot{\ifx\@let@token.\else.\null\fi\xspace}
\def\eg{\emph{e.g}\onedot}

\def\ie{\emph{i.e}\onedot}

\makeatother

\makeatletter
\newcommand*{\addFileDependency}[1]{
  \typeout{(#1)}
  \@addtofilelist{#1}
  \IfFileExists{#1}{\typeout{File #1 O.K.}}{\typeout{No file #1.}}
}
\makeatother

\newcommand*{\myexternaldocument}[1]{%
  \externaldocument{#1}%
  \addFileDependency{#1.tex}%
  \addFileDependency{#1.aux}%
}

\AtBeginDocument{%
    \crefname{appendix}{App.}{Apps.}%
    \Crefname{appendix}{Appendix}{Appendices}%
}

\AddToHook{cmd/appendix/before}{%
    \crefalias{section}{appendix}%
    \crefalias{subsection}{appendix}%
}

\usepackage{microtype}

\renewcommand{\paragraph}[1]{\vspace{.5em}\noindent\textbf{#1}}



%% file: math_commands.tex
\usepackage{amsmath,amsfonts,bm}

\def\eqref#1{eq.~(\ref{#1})}

\def\1{\bm{1}}

\DeclareMathAlphabet{\mathsfit}{\encodingdefault}{\sfdefault}{m}{sl}
\SetMathAlphabet{\mathsfit}{bold}{\encodingdefault}{\sfdefault}{bx}{n}



%% file: sec/0_teaser_sec.tex
\twocolumn[{%
\renewcommand\twocolumn[1][]{#1}%
\maketitle
\begin{center}
    \centering
    \captionsetup{type=figure}
    \includegraphics[width=\linewidth]{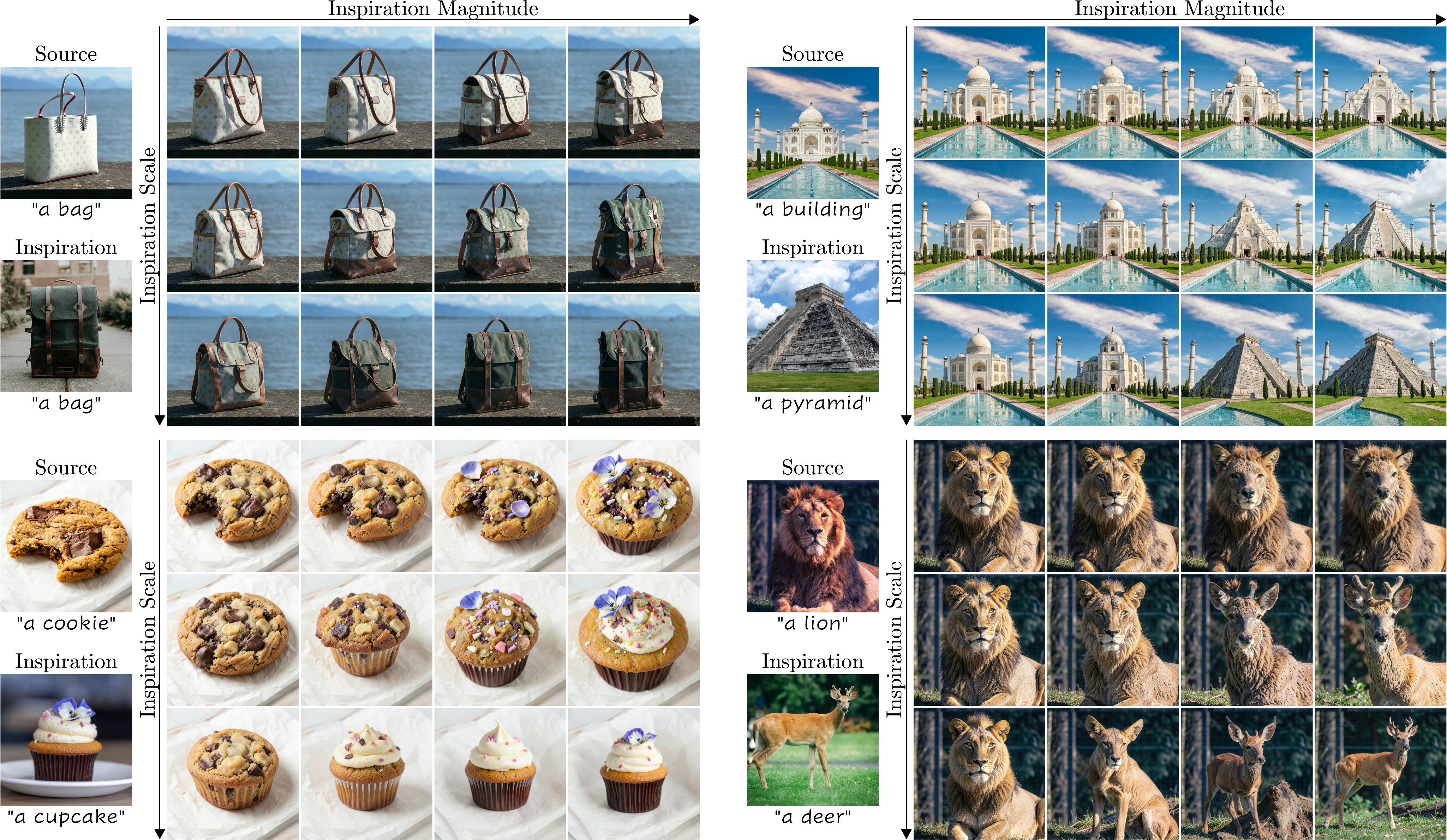}
    \captionof{figure}{
    \textbf{Inspiration Sliders.} 
    We present a training-free method to explore the diverse ways a reference can inspire changes to a source image.
    It provides two complementary controls over the inspiration magnitude and  the scales from which the source structure is influenced.
    }
    \label{fig:teaser}
\end{center}%
}]

%% file: sec/0_abstract.tex
\begin{abstract}

Inspiration is a catalyst for creativity, as novel ideas often originate from existing sources.
However, translating influences into concrete visual creations is a challenging process. 
While image editing models hold great promise for bridging this gap, they ask users to express their desired changes through carefully crafted textual prompts, requiring users to articulate an outcome they may not yet envision.
Visual references offer a more intuitive means of conveying creative intent.
Yet, existing reference-based image editing approaches typically produce a single interpretation of a source-reference pair, leaving unexplored the broader \emph{Inspiration Space} -- the many ways one image can inspire the transformation of another.
Inspirational editing can range from modifying subtle visual features while preserving the original structure to making substantial transformations that completely alter a subject's form.
To give users access to this space, we propose \emph{Inspiration Sliders}, a training-free method that uses a pretrained image-editing model to provide complementary controls over the spatial scales and the degree to which a reference image influences the edit. 
By allowing users to explore how a reference can inspire an edit result, Inspiration Sliders opens new possibilities for visual ideation and creative discovery.
Code and additional examples can be found on our \href{https://hilamanor.github.io/InspirationSliders/}{website}.

\end{abstract}

%% file: sec/1_intro.tex
\section{Introduction}\label{sec:intro}

Creative processes often begin with inspiration rather than a fully imagined outcome~\citep{eckert2000sources,dorst2001creativity}.
An existing image, object, or design may spark an idea for a new visual creation, without necessarily suggesting a single, well-defined result. 
However, translating this open-ended process into concrete visual creations remains challenging~\citep{eckert2000sources,goldschmidt1991dialectics}. 
Text-based image editing models~\citep{chen2025unireal, labs2025flux, bfl2025representation, wu2026omnigen2} have shown remarkable capabilities across various image manipulation tasks, making them promising tools for realizing visually inspired creations.
However, they require articulating the desired modifications through text, even when the users cannot yet fully envision, let alone describe, the visual outcome they wish to achieve.

Visual references provide a natural and intuitive alternative to text, allowing users to convey desired visual characteristics through images~\citep{gonccalves2014inspires,eckert2000sources}.
Indeed, reference-based image editing has been extensively studied through tasks such as subject replacement~\citep{yang2023paint}, appearance transfer~\citep{Liao2017Visual, park2020swapping}, and style transfer~\citep{gatys2016image}. 
Recent methods use pretrained text-to-image models~\citep{yang2023paint,yang2023imagebrush} and their textual capabilities~\citep{alaluf2024cross,chen2024anydoor,lu2026pairedit, he2025freeedit}, as well as text-based image editing models~\citep{manor2026spanning, gong2026relationadapter}, to perform a broader range of reference-guided edits.
However, existing approaches typically focus on a single task, realizing a specific interpretation of the source and reference images. This is while one reference can inspire many different transformations.

For example, consider a designer seeking to refresh a handbag using a backpack as inspiration (top left of \cref{fig:teaser}).
The backpack may inspire subtle changes, such as adding a reinforced leather bottom or a front flap, or a substantial redesign into a backpack-like form. The inspiration may even take some intermediate combination possibility. 
Similarly, an architect may reimagine the Taj Mahal in India as a Maya monument inspired by El Castillo in Mexico (top right of \cref{fig:teaser}).
The inspiration may subtly influence the monument's appearance, adding repetitive, geometrically precise patterns, or more drastically reshape it with stepped terraces or as an entirely pyramidal form.
These are not necessarily distinct editing tasks, but different interpretations of the same visual inspiration.
We therefore define the space of all possible ways in which a visual reference can inspire the transformation of a source image as the \emph{Inspiration Space}.

\begin{figure}
    \centering
    \includegraphics[width=0.8\linewidth]{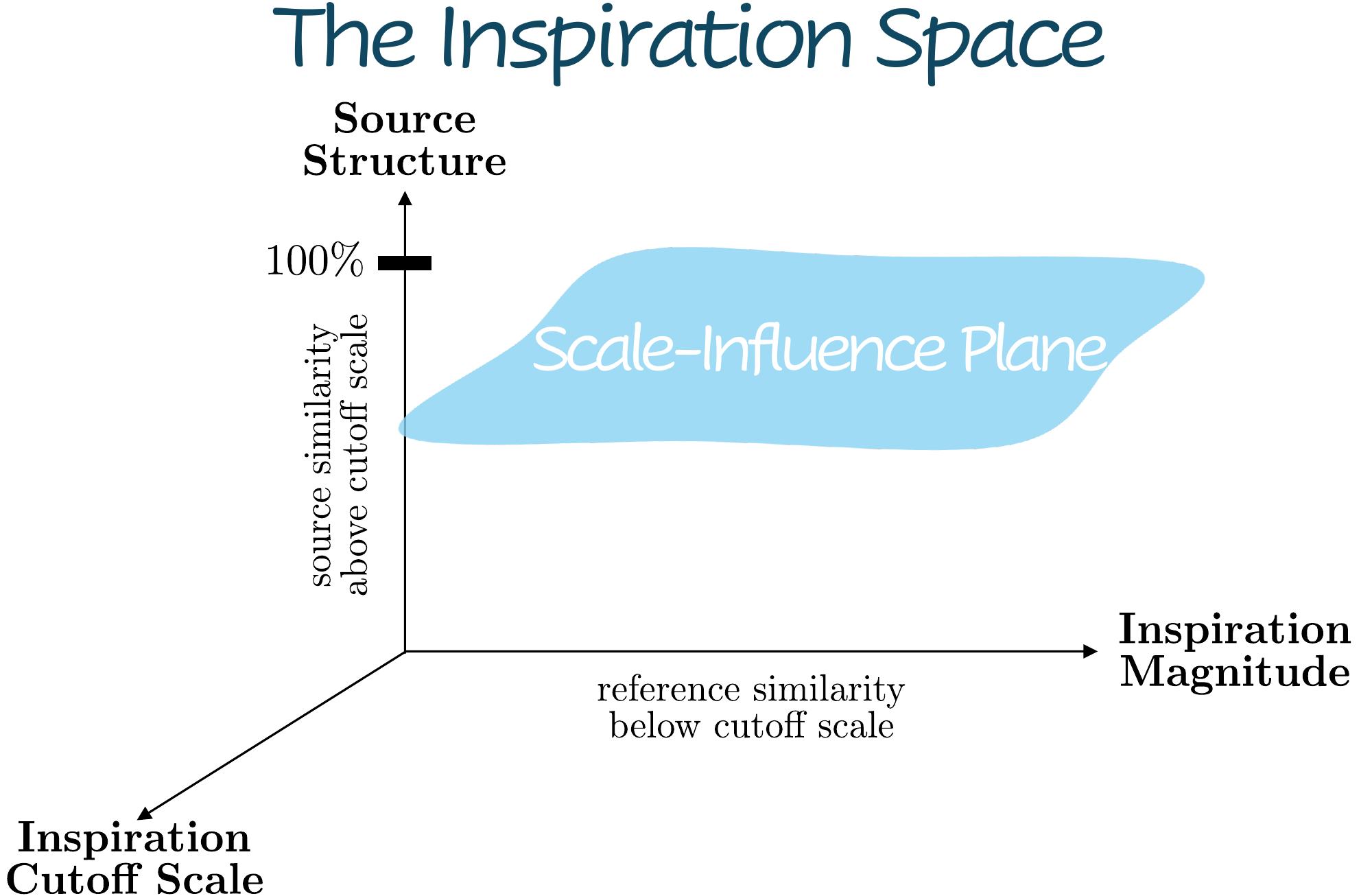}
    \caption{\textbf{The Inspiration Space and the \oursubspacefull.} 
    We define Inspiration Space as all possible ways a visual reference can inspire the edit of a source image. The figure depicts three axes within this high-dimensional space. 
    Here we focus on the \oursubspace, which corresponds to maximal source structure preservation and is spanned by two complementary axes: the ``inspiration cutoff scale'' and the ``inspiration magnitude''.
    }
    \label{fig:inspiration_space}
\end{figure}

While such inspiration is intuitively recognizable, pinpointing which reference aspects were incorporated, to what extent, and how they altered the source is challenging. 
Prior work often characterizes image edits by distinguishing between ``structure'' and  ``appearance'' (also referred to as ``texture'' or ``style'' depending on the context)~\citep{ImageAnalogies, gatys2016image, park2020swapping, alaluf2024cross, alimohammadi2025cora}. Structure is associated with coarser spatial scales while appearance with finer ones. Despite the widespread use of this terminology, there is no universally accepted cutoff scale separating the two, as it depends on the image content and its resolution. 
Rather than treating this cutoff as fixed, we argue that it is an important degree of freedom users should control to achieve their desired edits.

At a given cutoff scale, an edit can exhibit varying degrees of inspiration, which we associate with similarity to the reference image at scales up to the cutoff. We term this ``Inspiration Magnitude'' (left to right in each grid of \cref{fig:teaser}). 
Similarly, ``Source Structure'' describes the degree of source structure preservation, which we associate with similarity to the source image at scales above the cutoff. 
The chosen cutoff defines the ``Inspiration Cutoff Scale'' (labeled ``Inspiration Scale'' in \cref{fig:teaser}, top to bottom).
These three axes span an important subset of the Inspiration Space. 
Within it, we focus on the \emph{\oursubspacefull} (\oursubspace), which corresponds to maximal source structure preservation at scales above the cutoff, as illustrated in \cref{fig:inspiration_space}.

\begin{figure}
    \centering
    \includegraphics[width=\linewidth]{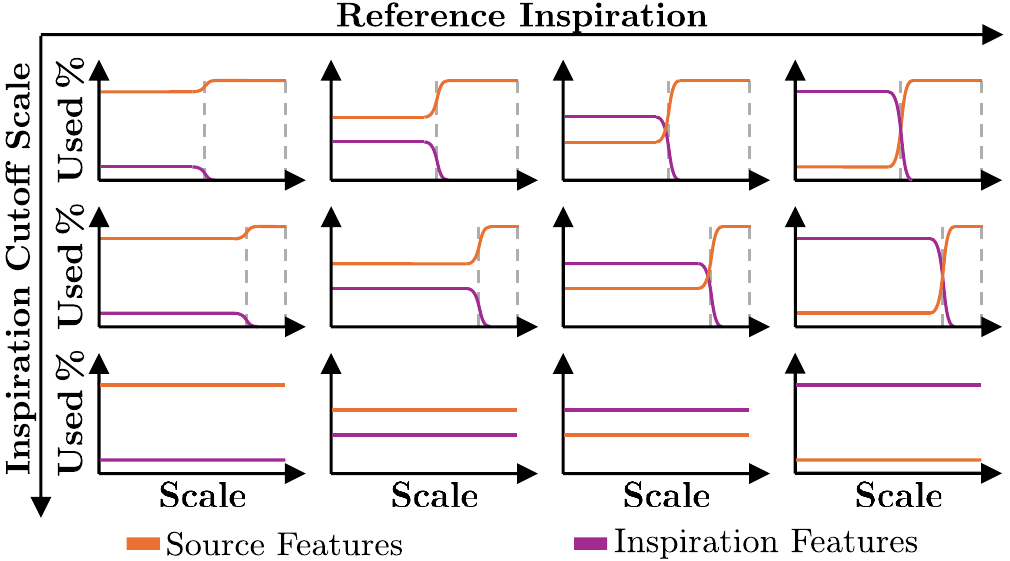}
    \caption{\textbf{The intuition behind \ourname.} 
    Each edit corresponds to choosing from which scale interpolation will occur, determining the preserved source structure (row), and what amount of features will be taken from the source or reference images, controlling the inspiration magnitude (column).
    }
    \label{fig:freqs}
\end{figure}

Many existing reference-based editing results fall somewhere inside the Inspiration Space, even inside and around the \oursubspace, but, to the best of our knowledge, none deliberately explore it. 
To this end, we introduce \emph{\ourname}, a training-free approach that provides simple, complementary controls over cutoff scale and inspiration magnitude. 
Intuitively, we first select the minimal scale from which the source structure is preserved (a row in \cref{fig:freqs}), then vary the reference influence on the remaining, finer scales by gradually mixing in reference features (a column in \cref{fig:freqs}).
Specifically, we leverage the coarse-to-fine progression of flow-based generation, using the timestep at which reference features are introduced as a proxy for the cutoff scale .
We then mix intermediate attention features from the reference into the source to control its influence on the resulting edit.

Extensive quantitative evaluations and a user study demonstrate that \ourname explores diverse regions of the \oursubspace beyond existing approaches and constructed baselines, while maintaining high visual quality.
Our method enables users to translate creative ideas into visual creations, opening new possibilities for visual ideation and discovery.

%% file: sec/2_related.tex
\section{Related work}
\label{sec:related_work}

\begin{figure*}
    \includegraphics[width=\linewidth]{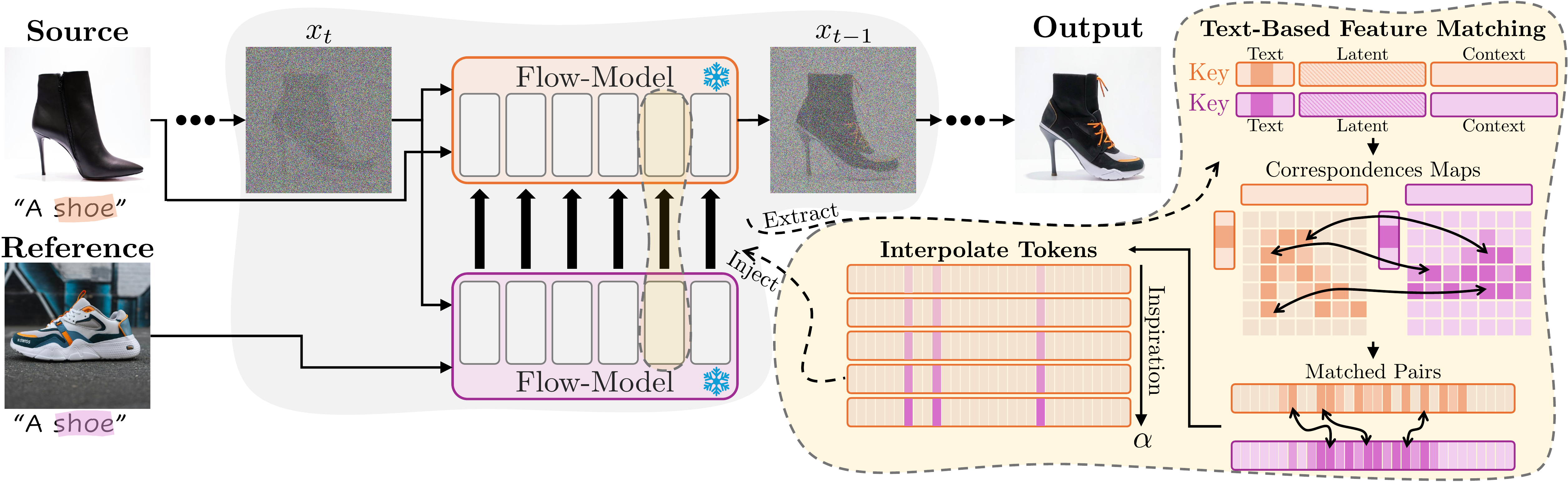}
    \caption{\textbf{\ourname overview.} 
    Given source and reference images, we employ two generation branches: a generative branch (orange) and a reference branch (purple).
    Both are initialized with the same noise $x_T$ and share the latent $x_t$ produced by the generative branch at the previous timestep.
    The feature manipulation module (yellow) extracts queries, keys, and values from both branches, and computes text-based query-key similarity to establish correspondences maps.
    Then context features are matched based on text-relevance ranking. Finally, matched tokens are interpolated according to the inspiration magnitude $\alpha$, before being injected into the generative branch.
    }
    \label{fig:method_overview}
\end{figure*}

\paragraph{Reference-based image editing.} 
Visual references have been widely used to guide a variety of image editing tasks, 
from whole-image edits, such as style transfer~\citep{gatys2016image}, to subject-level edits, such as appearance transfer~\citep{Liao2017Visual, park2020swapping} or subject replacement~\citep{yang2023paint}.
Early neural approaches relied on training or test-time optimization~\citep{gatys2016image, park2020swapping, tumanyan2022splicing, yang2023paint, chen2024anydoor, he2025freeedit}. Recent training-free approaches leveraged the generative priors of pretrained text-to-image models~\citep{chung2024style, li2025reversible, alaluf2024cross, Kim_2025_BMVC, gong2025fcat, go2026eye, gu2026training}.
However, these methods typically target specific, predefined edits, exploring only limited regions of the Inspiration Space. In contrast, our approach aims to explore the full \oursubspace.

\paragraph{Visual concept recombination.}
Visual inspiration has been studied through the decomposition and recombination of visual concepts.
Inspiration Tree~\citep{vinker2023concept} decomposes visual concepts into distinct aspects that can be recombined to inspire novel ideas, while Inspiration Seeds~\citep{goldberg2026inspiration} generates non-literal combinations of concepts drawn from two images.
Other approaches combine visual attributes extracted from multiple images~\citep{dorfman2025ip, garibi2025tokenverse} or learn semantic operators for manipulating visual concepts~\citep{richardson2025pops}.
In contrast, we investigate the different ways a reference image can inspire the transformation of a given source image.
Importantly, we provide continuous control over the degree of drawn inspiration.

\paragraph{Editing sliders.}
While early continuous image editing work focused on predefined manipulations, \cite{sharma2024alchemist, magar2025lightlab, parihar2024precisecontrol, gandikota2024concept}, recent approaches extend continuous control to general text-guided edits~\citep{parihar2026kontinuous, zarei2026slideredit, wolf2026continuous, ekin2026unreasonable, huberman2026token}. 
Another line of work explores unsupervised discovery of semantic editing directions~\citep{haas2024discovering, manor24zero}, allowing users to explore variations in the model's interpretation.
In contrast, our method uses a visual reference rather than the desired manipulation directly, while providing continuous control over how the reference inspires the transformation of the source image.

\paragraph{Image morphing.}
Image morphing~\citep{wolberg1998image} aims to generate smooth visual transitions between two images.
Recent approaches leverage the rich generative priors of pretrained text-to-image models to produce plausible intermediate images~\citep{zhang2024diffmorpher, zheng2026flowmorph, cao2025freemorph, huberman2026token}.
Unlike image morphing, which interpolates between fixed endpoints, we explore how a reference image can inspire different transformations of a source image, while controlling the different possible cutoff scales.

%% file: sec/3_preliminaries.tex
\section{Preliminaries}\label{sec:preliminaries}

We use FLUX.2~\citep{bfl2025representation} as our pre-trained image editing model. This model supports editing based on a text prompt and a context image.
The context image $I$ and text prompt $c$ are encoded into the model's latent space and text embedding space, respectively. 
Sampling (or editing) starts by drawing an initial random noisy latent $x_T$ and gradually denoising it over $T$ steps conditioned on the context image and the prompt. 
At each timestep $t$, the model predicts a flow direction to update the current latent, $x_t$, towards the next latent, $x_{t-1}$, until producing the clean result, $x_0$.
Specifically, as common in image-editing flow models~\citep{labs2025flux, wu2025qwen}, 
the noisy latent and the encoded context image are flattened and concatenated into an input token sequence, which is processed alongside the embedded prompt by the model's DiT~\cite{peebles2023scalable}, consisting of multiple attention modules. 
For a layer $l$ and timestep $t$, we denote the current latent input's text tokens as $E^{l,t}$, the noisy latent tokens as $x^{l,t}$, and the context image tokens as $I^{l,t}$. 
After modality-specific or shared projections, these tokens are concatenated as $[E^{l,t}, x^{l,t}, I^{l,t}]$ before attention.
Importantly, while the image and text tokens interact throughout the model, they largely retain their modality-specific structure in intermediate layers~\citep{shin2025exploring,ge2026vision,pmlr-v267-lu25v}.

%% file: sec/4_method.tex
\section{Method}\label{sec:method}

Given a source image $I_s$ and a reference inspiration image $I_r$, 
we aim to enable controlled navigation of the \oursubspace by editing the source with varying inspiration cutoff scales and magnitudes.
We do so in a training-free manner by modifying the generation process of a pretrained, attention-based, text-conditional image-editing model.

Our method, illustrated in \cref{fig:method_overview}, maintains two generation branches: a generative branch conditioned on $I_s$ (orange), where feature manipulation occurs, and a reference branch conditioned on $I_r$ (purple). 
Both branches are initialized with the same random noisy latent $x_T$.
At each subsequent timestep, both branches receive the same latent $x_t$, the output of the generative branch's previous timestep. 
This informs the reference branch of the evolving modifications introduced in the generative branch.

\subsection{Text-based feature matching}\label{sec:method_text_based_matching}

We first establish correspondences between the source and reference images by leveraging the model's text conditioning.
Consider an attention module at a layer $l$ and generation timestep $t$.
We extract from the attention's query text tokens only those corresponding to the subject described in the prompt $c$, denoted $E^{l,t}_c$ (\eg, ``shoe'' in \cref{fig:method_overview}). 
We then compute their average similarity to the key's context tokens $I^{l,t}$, obtaining a text correspondence map
\begin{equation}
    M^{l,t}=\frac{1}{|E^{l,t}_c|}\sum_i^{|E^{l,t}_c|}[E^{l,t}_c]_iI^{l,t}.
\end{equation}
Here, the sum aggregates the similarities across all subject text tokens.
We compute this map independently for the generative and reference branches, yielding $M^{l,t}_s$ and $M^{l,t}_r$, respectively (illustrated at the right side of \cref{fig:method_overview}).
Each map scores the relevance of the context tokens to the subject described by $c$.
By operating through the model's textual space, these maps identify desired characteristics even when the source and reference subjects differ substantially in appearance, structure, or location. 
For example, although both maps use the same ``shoe'' text tokens, their high-scoring regions trace the distinct shapes of the boot and sneaker (darker regions in \cref{fig:method_overview}).

Next, we match source and reference features based on their correspondence maps.
Specifically, we independently normalize each map $M^{l,t}$ and discard positions with scores below a threshold $\tau$ (\eg, lightest-shade tokens in \cref{fig:method_overview}).
We then sort the remaining positions by score and pair them by rank, matching context tokens from the generative and reference branches, $I^{l,t}_s$ and $I^{l,t}_r$, \ie, by their relative relevance to the concept conveyed in $c$ (black arrows between the maps and the same flattened context vectors in right side of \cref{fig:method_overview}). 
When the two lists differ in length, we apply a simple length-matching protocol before pairing (See \cref{app:upsampling}).

Importantly, unlike attention-based appearance transfer methods~\citep{alaluf2024cross, go2026eye}, which rely on direct cross-image feature matching, we establish correspondences via the semantic relevance of source and reference features to a textual concept.

\subsection{Continuous editing}\label{app:continuous}

\begin{figure*}
    \centering
    \includegraphics[width=\linewidth]{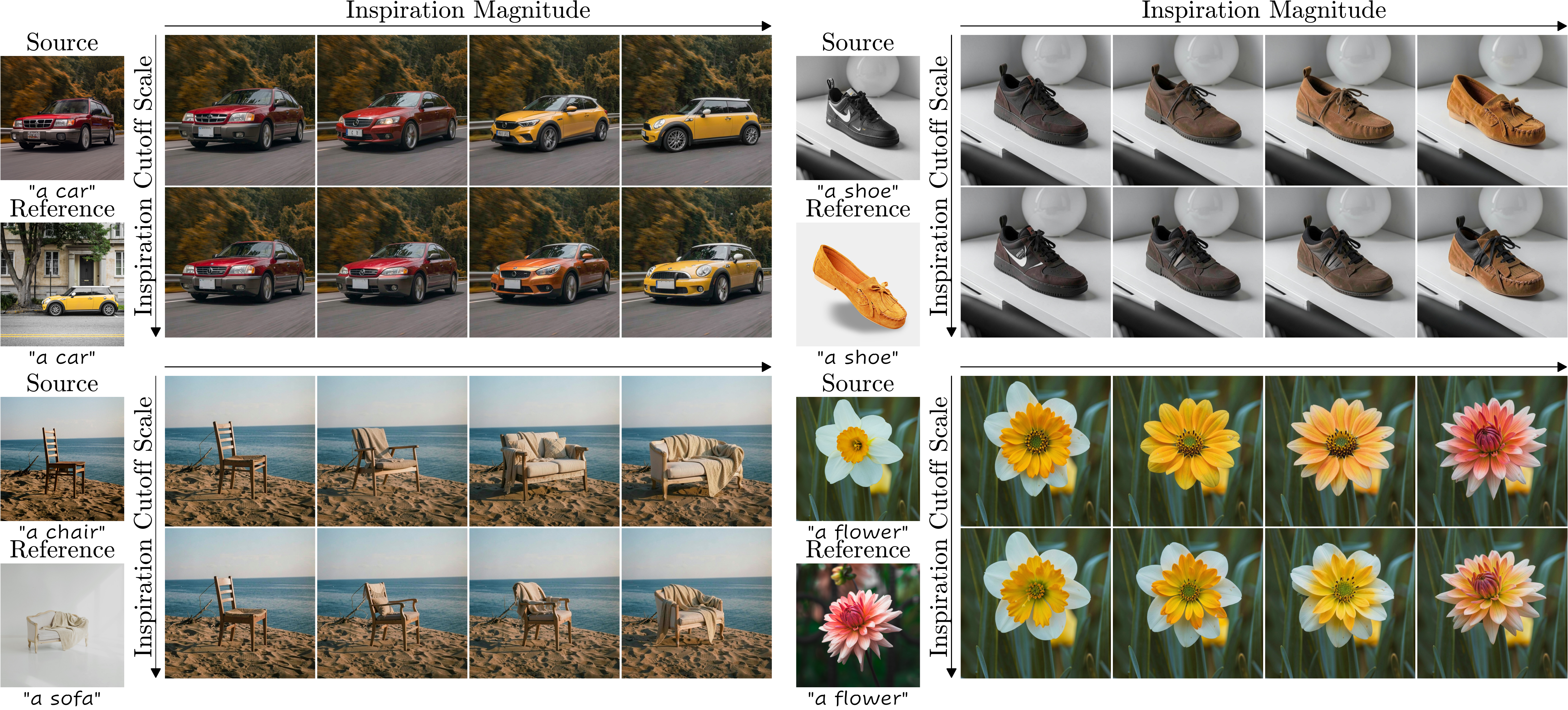}
    \caption{\textbf{\ourname Results.} 
    Our method generates non-trivial combination between a source and reference, across different inspiration cutoff scales and inspiration magnitudes.
    In all grids, the top row uses $(T,t)=(4,4)$.
    The bottom row uses $(T,t)=(6,5)$ in the left grids and $(T,t)=(4,3)$ in the right grids.
    Columns correspond to $\alpha\in\{0.25,0.5,0.75,1\}$.}
    \label{fig:results}
\end{figure*}

Having established correspondences between the source and reference features, we control the inspiration magnitude by interpolating reference attention features into the generative branch. 
Specifically, we linearly interpolate matched key and value context features from both branches, based on the ordered pairing (left part of the yellow box in \cref{fig:method_overview}),
\begin{equation}
    F_\alpha^{l,t} = (1-\alpha)F_s^{l,t} + \alpha F_r^{l,t}.
\end{equation}
Here, $\alpha\in[0,1]$ is the interpolation parameter and $F$ denotes the key or value context features of both branches, selected, ordered, and length-matched according to the established correspondences.
The interpolated features are then injected into the generative branch at the corresponding positions.

At $\alpha=0$, the generative branch retains its original features, while increasing $\alpha$ progressively increases inspiration's influence on the edit. 
Importantly, since features are matched according to their relevance to the text, this interpolation facilitates a semantic transfer of subject characteristics, producing a gradual spectrum of reference inspired edits.

When the source and reference subjects differ substantially, a shared prompt $c$ may cause unintended changes, as the model attempts to align both images with the same textual description.
We therefore adopt prompt interpolation, as commonly used in image morphing~\citep{zhang2024diffmorpher}, conditioning the two branches on separate prompts $c_s$ and $c_r$, when computing their respective correspondence maps.
We then introduce a third, output-generating branch conditioned on the interpolated prompt embedding $e_\alpha=(1-\alpha)e_s+\alpha e_r$, into which we inject the interpolated attention features.
This allows the generated result to incorporate aspects of both subjects without being constrained by either endpoint prompt alone.

\begin{figure*}
    \centering
    \begin{subfigure}{\linewidth}
        \centering
        \includegraphics[width=\linewidth]{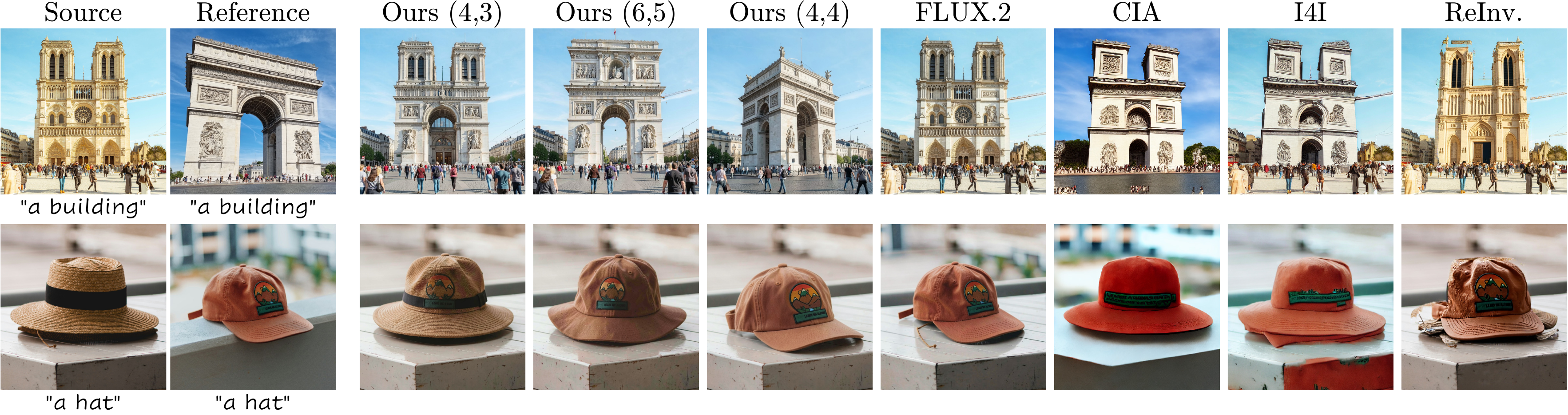}
    \end{subfigure}

    \begin{subfigure}{\linewidth}
        \centering
        \includegraphics[width=\linewidth]{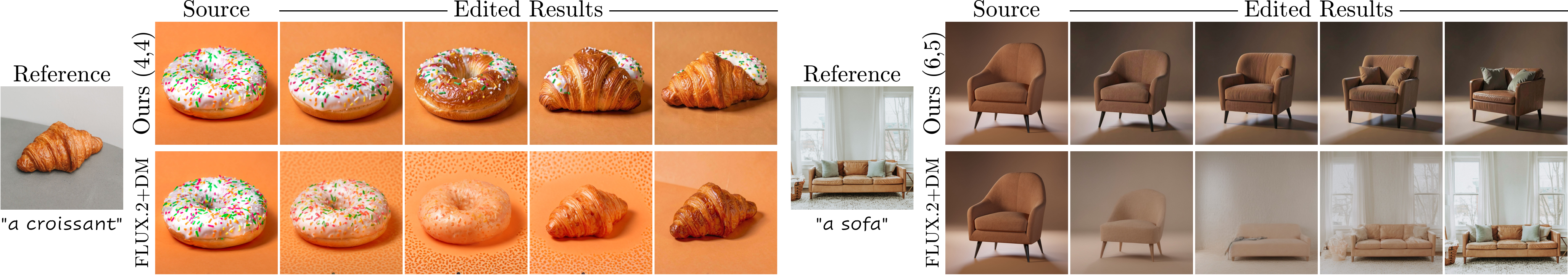}
    \end{subfigure}

    \caption{\textbf{Qualitative comparisons.} Ours $\alpha=1$ and baseline comparison (top), and sliders comparison (bottom). Unlike competing methods, \ourname produces novel combination of the source and reference images for different inspiration cutoff scales. 
    Additionally, our method intermediate results are coherent, diverse, and populate different regions of the \oursubspace.
    The $(T,t)$ setting for our approach is denoted next to the ``Ours'' label.
    The different edited columns in the slider comparisons (bottom) correspond to $\alpha\in\{0.25,0.5,0.75,1\}$.}
    \label{fig:comparisons}
\end{figure*}

\subsection{Inspiration cutoff scale control}
Attention feature interpolation affects both subject structure and appearance. To control them separately, we leverage the progressive nature of flow-based models by introducing feature interpolation only from a chosen intermediate timestep $t$ onward.
Since earlier stages of generation primarily establish the coarse image structure~\cite{rissanen2023generative}, delaying interpolation allows the source structure to develop before reference features are introduced, restricting reference influence to finer-scale details, preserving more of the source structure.
Varying the total number of generation steps further refines control over the interpolation starting point, allowing for more gradual adjustments to structural preservation.

Importantly, the starting timestep $t$ and the interpolation strength $\alpha$ are controlled independently.
$\alpha$ determines how strongly reference features contribute, while $t$ determines when they are introduced.
These complementary controls enable navigation of the \oursubspace across inspiration magnitudes and cutoff scales within a unified, training-free framework.

%% file: sec/5_experiments.tex
\section{Experiments}\label{sec:experiments}

\paragraph{Implementation details.} 
We use FLUX.2-klein-4B~\citep{bfl2025representation} as our pretrained image editing model. 
For each source-reference pair, we generate 24 edits across three  inspiration cutoff scales and eight inspiration magnitudes.
Specifically, for the three cutoff scales we use $(T,t)\!=\!(4,4)$, $(6,5)$, and $(4,3)$, ordered from highest to lowest cutoff scales, where $T$ is the total number of flow steps and $t$ is the interpolation starting step. 
For each cutoff scale, we sample eight linearly spaced inspiration magnitudes constituting a slider, $\alpha\in(0,1]$. 
In all experiments we set $\tau=0.5$.

\vspace{-1pt}
\paragraph{Dataset.} 
We collect 80 diverse royalty-free images, spanning buildings, flowers, animals, pastries, bags, cars, furniture, and accessories.
We pair all images within each category as source-reference pairs, with additional cross-category pairs, yielding a total of 470 pairs. Further details are in \cref{app:dataset_info}. 

\vspace{-1pt}
\paragraph{Baselines.}
To the best of our knowledge, no existing method explicitly explores the \oursubspace. 
We therefore construct a set of baselines aimed at covering different regions of this space.
First, we consider existing reference-based editing methods that incorporate substantial reference influence but differ in how they treat the source structure: 
subject replacement and appearance transfer.
For subject replacement, we evaluate ReInversion~\citep{li2025reversible}, a training-free method based on FLUX.1-Kontext~\citep{labs2025flux}, and direct prompting of FLUX.2, the pretrained editing model underlying our method (see \cref{app:baseline_details} for details).
For appearance transfer, we evaluate Cross-Image Attention (CIA)~\citep{alaluf2024cross} and Eye-for-an-Eye (I4I)~\citep{go2026eye}, two training-free attention-based methods built on Stable Diffusion 1.5~\citep{Rombach22LDM}.
To extend the baseline coverage toward lower reference influence, we extend them to slider-based baselines by interpolating between the source image and its edited result using three image morphing methods: 
DiffMorpher (DM)~\citep{zhang2024diffmorpher}, FreeMorph~\citep{cao2025freemorph}, and FlowMorph~\citep{zheng2026flowmorph}.
We use FLUX.2 to generate the edited endpoints for the morphing approaches, as it quantitatively outperforms the evaluated editing baselines (see \cref{sec:quant}).

\subsection{Qualitative evaluation}

\Cref{fig:teaser,fig:results} demonstrate the diverse reference-inspired edits produced by \ourname across different categories, subject sizes, structures, and poses.
Our method produces non-trivial intermediate edits that combine low- and high-level aspects of both images, yielding novel combinations that support creative exploration.

The top part of \cref{fig:comparisons} compares our results at different inspiration cutoff scales with $\alpha=1$ against existing reference-based editing baselines.
When the cutoff scale is low, $(T,t)=(4,3)$, the edits primarily modify the subjects' colors and textures, such as Notre-Dame's ornaments and the hat's material.
At a medium cutoff scale, $(T,t)=(6,5)$, they introduce more substantial structural changes to the subjects while largely retaining their original placement.
Finally, the highest cutoff scale, $(T,t)=(4,4)$, enables more pronounced transformations, reshaping Notre-Dame into an Arc de Triomphe-like structure and the straw hat into a baseball cap.
Importantly, our method largely preserves the source background across these transformations.
In contrast, FLUX.2 frequently produces near-copies of either the source or reference image (see \cref{sec:quant}), appearance transfer methods primarily modify color and texture without introducing novel structural changes, and ReInversion produces edits that remain very close to the source.

The bottom part of \cref{fig:comparisons} compares our sliders against FLUX.2$+$DM~\cite{zhang2024diffmorpher}, the best-performing slider baseline (see \cref{sec:quant}).
Our method produces coherent intermediate edits with meaningful transitions across inspiration magnitudes while maintaining high visual quality. In contrast, the morphing-based slider baseline introduces noticeable visual artifacts, reducing the quality of the intermediate steps. 

\begin{figure}
    \centering
    \includegraphics[width=\linewidth]{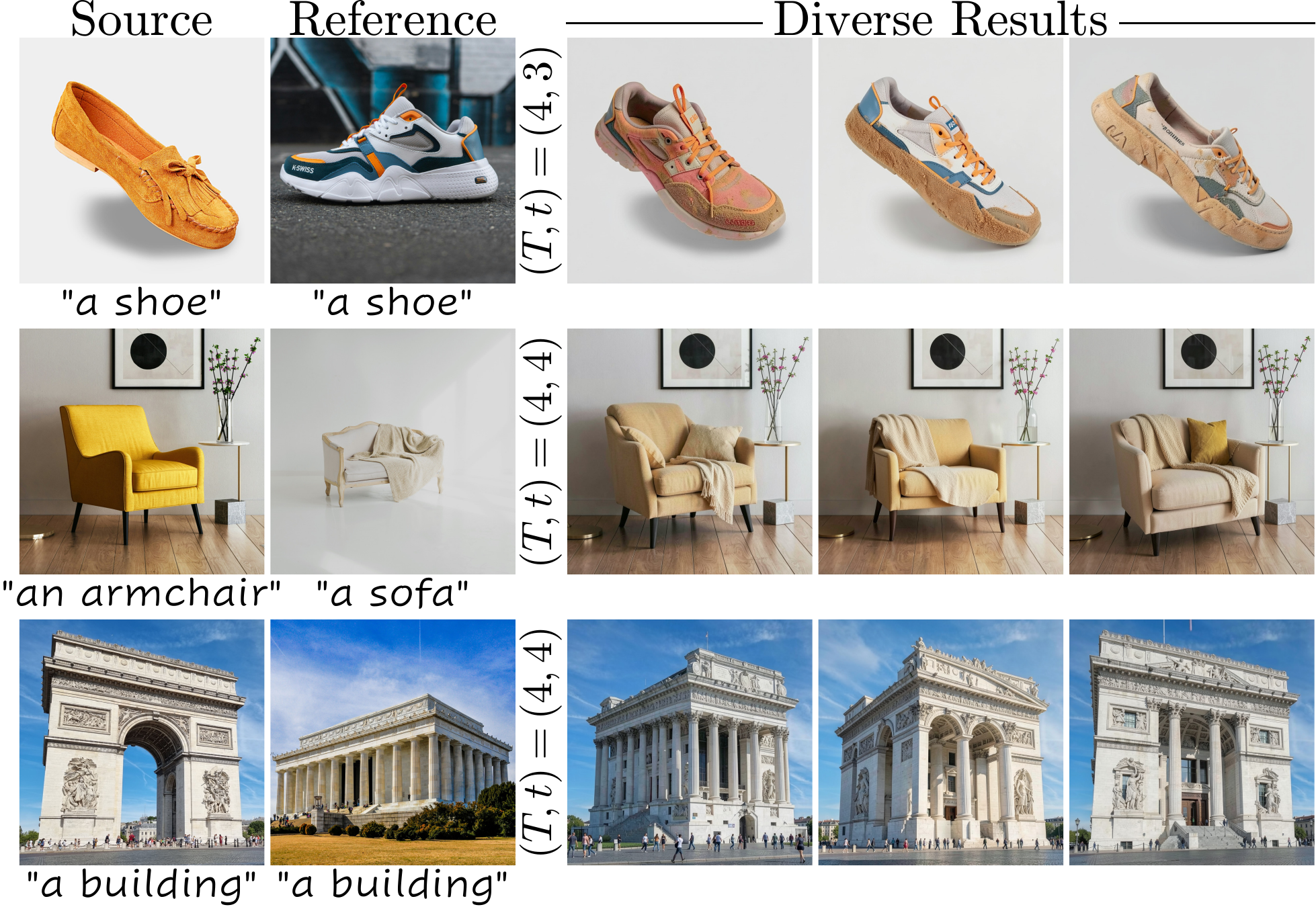}
    \caption{\textbf{\ourname diverse results.} 
    Varying the random seed produce distinct reference-inspired edits for the same inspiration cutoff scale and magnitude, enables multiple creative interpretations. Further details are provided in \cref{app:diverse}.}
    \label{fig:diverse}
\end{figure}

\paragraph{Diverse results.} By resampling with different seeds, \ourname produces diverse inspired edits even at fixed inspiration cutoff scales and magnitudes (\cref{fig:diverse}). 
This illustrates that a point in the \oursubspace corresponds to a distribution of possible interpretations rather than a unique output, further supporting creative exploration.

\paragraph{Multiple inspirations.} 
\ourname enables chaining edits by reusing an edited output as the source in a subsequent edit. We illustrate such examples in \cref{app:multiple_inspirations}.

\subsection{Quantitative evaluation}\label{sec:quant}

Quantitatively evaluating reference-inspired editing is challenging, as different interpretations of the same inspiration may favor different balances of inspiration scale and magnitude.
As illustrated in \cref{fig:results}, these interpretations range from subtle appearance changes to substantial structural transformations, making a single similarity measure insufficient to characterize the edits.
We therefore evaluate background and source preservation, reference similarity, consistency, and visual quality, as well as performing a user preference study. 
Together with our qualitative results, these evaluations serve as complementary proxies for assessing our ability to explore the \oursubspace and our edits quality.

\begin{figure}
    \centering
    \includegraphics[width=\linewidth]{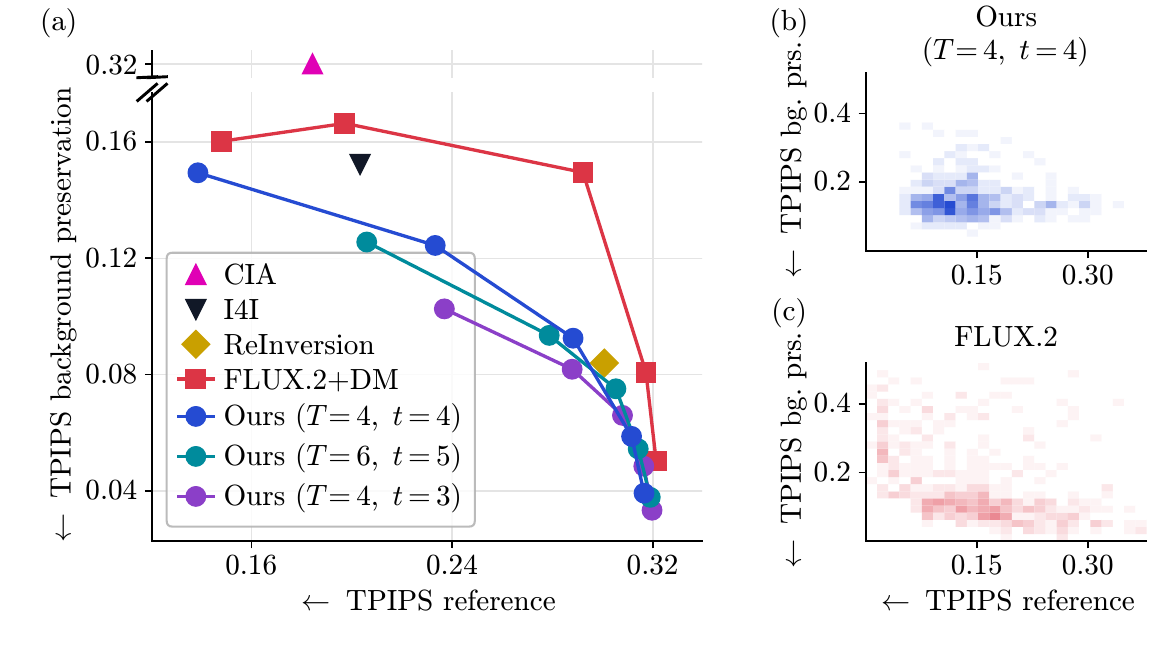}
    \caption{\textbf{Quantitative comparisons.} 
    (a) \ourname achieves better background preservation than the baselines at comparable levels of inspiration magnitude, measured using TPIPS (lower is better).
    (b,c) Joint distributions of TPIPS reference and TPIPS source background for our method ($T=4,t=4,\alpha=1$) and FLUX.2, respectively. Our results exhibit a more concentrated distribution, indicating greater consistency across image pairs.
    }
    \label{fig:metrics}
\end{figure}

\begin{figure}
    \centering
    \includegraphics[width=\linewidth]{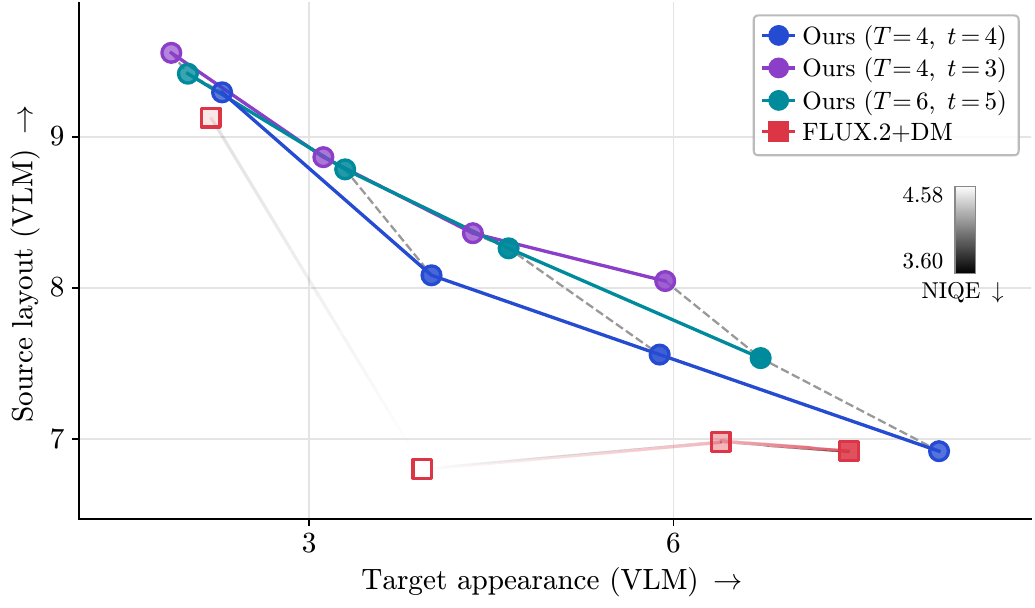}
    \caption{\textbf{Source layout preservation versus reference appearance similarity.}
    Our balance of the tradeoff is favorable (higher is better on both axes), across inspiration cutoff scales and magnitudes.
    Along each curve, markers correspond to $\alpha\in\{0.25,0.5,0.75,1\}$ from left to right.
    Marker and line opacity encode image quality measured by NIQE (lower is better), highlighting the degradation introduced by morphing-based interpolation.
    }
    \label{fig:metrics_inspiration}
\end{figure}

First, we evaluate the tradeoff between source background preservation against reference inspiration (\cref{fig:metrics}a).
We employ TPIPS~\cite{wang2026tpips}, a text-conditioned perceptual similarity metric shown to align well with human judgment. Lower TPIPS scores indicate greater similarity between images w.r.t.~a given prompt.
We measure background preservation by computing TPIPS between the edited and source images using the prompt ``background''. As a proxy for reference similarity (``TPIPS reference''), we average TPIPS between the edited and reference images over the prompts ``subject style'', ``subject texture'', and ``subject color''.
Since the intended transformations concern only the source subject, lower background TPIPS scores are always preferable. 
Among the morphing-based slider baselines, we show only FLUX.2$+$DM, which performs best, and report the others in \cref{app:additional}.
For our method and FLUX.2$+$DM, we evaluate the edited endpoint ($\alpha=1$, the leftmost marker on each curve) and four intermediate levels, $\alpha\in\{0.125,0.25,0.5,0.75\}$.
Across all inspiration cutoff scales, our method consistently achieves better background preservation than the baselines at comparable levels of reference inspiration.
This shows we can incorporate even substantial reference influence while minimizing unintended changes to the rest of the scene.

Beyond the average performance in \cref{fig:metrics}a, we examine the consistency of the generated edits.
Using image similarity metrics to identify potential copying failures, we find that FLUX.2 produces near-copies of the reference in $19.8\%$ of cases and leaves the source nearly unchanged in $1.7\%$, compared to at most $0.4\%$ and $0\%$, respectively, for our method.
\Cref{fig:metrics}b,c further illustrates this difference through the joint distributions of TPIPS reference and TPIPS background preservation for our method with $(T,t)=(4,4),\alpha=1$ and FLUX.2 (leftmost points on the blue and red curves, respectively).
While FLUX.2 exhibits considerable variation across image pairs, our results form a more concentrated distribution, suggesting more consistent reference similarity and background preservation across image-pairs.

We next evaluate the tradeoff between source layout preservation and reference appearance similarity using VLM-based measures.
We employ Qwen3-VL-32B-Instruct~\citep{yang2025qwen3} as a VLM-judge, following prior work showing their judgments align well with human assessments~\citep{Yi2025Diffusion}.
Given the source, reference, and edited images, we ask the VLM to rate source layout preservation and reference appearance similarity on a scale of $0-10$.
The latter is computed by averaging five scores assessing similarity to the reference in terms of color, texture, style, shape, and pose. Further details are in \cref{app:vlm_judge}.
We evaluate our method across three inspiration cutoff scales and inspiration magnitudes $\alpha\in\{0.25,0.5,0.75,1\}$, alongside FLUX.2$+$DM.

\Cref{fig:metrics_inspiration} shows that at comparable reference appearance similarity, our method generally preserves more source layout than FLUX.2$+$DM, particularly at lower inspiration cutoff scales.
For FLUX.2$+$DM, reducing $\alpha$ from $1$ to $0.5$ substantially reduces reference appearance similarity while yielding only a modest improvement in source layout preservation.
Our method thus achieves a favorable balance between reference appearance similarity and source preservation, complementing our background preservation analysis.

\Cref{fig:metrics_inspiration} also supports the complementary roles of our two controls. 
Across all inspiration cutoff scales, increasing $\alpha$ monotonically increases target appearance similarity, consistent with its intended control over inspiration magnitude.  
Similarly, at fixed $\alpha$ (gray dashed lines, \eg, the  $\alpha=1$ rightmost markers), increasing the inspiration cutoff scale monotonically reduces source layout preservation, consistent with allowing more substantial structural transformations.

The VLM evaluation does not account for image quality. 
Although FLUX.2 produces high-quality results, combining it with any morphing method introduces artifacts in intermediate results. 
We evaluate this degradation using NIQE~\cite{mittal2012making} (lower is better), averaged across each slider sequence. 
FLUX.2$+$DM achieves an average NIQE of $4.4$, compared to $3.8$, $3.8$, and $3.9$ for our settings $(T,t)=(4,4)$, $(6,5)$, and $(4,3)$, respectively.
These scores are visualized via opacity in \cref{fig:metrics_inspiration}. 

To evaluate user preferences, we conducted a two-alternative forced choice user study comparing \ourname against FLUX.2$+$DM. 
Participants were shown a reference image and two sliders in randomized order, each starting from the same source image and containing five edits. Users were asked to select the better inspiration slider. 
Across $1000$ responses from 50 forms, covering 60 slider examples, participants  preferred our method in $68.1\%$ of cases ($95\%$ Wilson CI: $65.1\%-70.9\%$), indicating a clear preference for \ourname. 
Details appear in \cref{app:user_study}.

Overall, our evaluations show that \ourname produces consistent, high-quality edits for varying inspiration cutoff scales and inspiration magnitudes, achieving favorable balances between source preservation and reference similarity.
Our qualitative results and user study provide complementary evidence of our ability to explore diverse reference-inspired transformations, while maintaining high visual quality.
Additional experimental details and results are provided in \cref{app:impl_detail,app:additional}, including additional image-quality metrics (\eg, KD-DINO), the remaining morphing baselines, and details regarding the consistency analysis.
\Cref{app:additional} also includes comparisons of visual quality and transition smoothness against morphing-based sliders constructed from our $\alpha=1$ endpoints.

\paragraph{Ablations.} We ablate key design choices against simpler alternatives, including cosine-similarity matching, no matching, per-layer vs.~aggregated correspondence maps, query interpolation, and varying $\tau$. 
As shown in \cref{app:abaltion}, our configuration achieves a favorable balance between background preservation and reference similarity. 
Without matching, interpolation produces morphing-like behavior due to the lack of spatial alignment.
Without relevance filtering ($\tau=0$), text-based ranking still establishes correspondences but includes background features, reducing its preservation.
Conversely, as text-based attention maps provide only approximate spatial localization~\citep{tang2023daam}, relevance filtering may discard some subject features.
Cosine-similarity matching may recover some of these features but also introduces irrelevant background features, compromising background preservation and control over the intended edit.
Aggregated maps yield comparable, sometimes slightly better results, but incurs additional computation when prompts differ.
We further show that different references yield distinct edits for identical source images and prompts, indicating that the edits are not dictated solely by text. 
Detailed results appear in \cref{app:abaltion}.

%% file: sec/6_conclusion.tex
\section{Conclusions}\label{sec:conclusions}

We introduced \ourname, a training-free method that, to the best of our knowledge, is the first to enable controlled exploration in the \oursubspacefull. 
By providing control over the scale cutoff and reference influence, our method enables users to explore different interpretations of the same visual inspiration, supporting creative exploration and ideation. 
Our qualitative results demonstrate diverse source-reference transformations, while quantitative evaluations using proxy metrics show that \ourname outperforms all constructed baselines in preservation-similarity trade-offs and visual quality. A user study further demonstrates a strong preference for our method over the best-performing slider baseline.
While text-based feature matching enables semantic transfer between subjects, it currently limits \ourname to subject-level edits, rather than global transformations such as style transfer. 
In addition, matching features by their textual relevance does not guarantee structural correspondence between source and reference. 
Finally, our evaluation metrics only indirectly assess the inspiration cutoff scale, as differences in alignment, appearance, and geometry between the source and edited images make such direct measurement challenging.
We further discuss the limitations in \cref{app:limits}.
Future work could extend our approach to global transformations and explore additional meaningful dimensions of the Inspiration Space.

%% file: sec/7_statements.tex
\section*{Acknowledgments}
This research was partially supported by the Israel Science Foundation (ISF) under Grant no.~2318/22 and by the Joseph and Sadie Danciger Chair in Engineering. 
The research of HM was supported by the Planning and Budgeting Committee of the Israeli Council for Higher Education.

\section*{LLM Usage Statement}

LLMs (ChatGPT, Gemini) were mainly used to polish the text, and refine its clarity and fluency.
They also assisted with finding relevant related work. 
Codex (with GPT 6.1 Sol) assisted with creating figures and with coding our experiments. 
LLMs were not used for research ideation or for interpreting results. 
We take full responsibility for the content of this work, including all text, claims, or artifacts generated with the help of generative AI.

%% file: sec/X0_app_techincal_details.tex
\section{Technical details}\label{app:impl_detail}

\subsection{Length matching protocol for different sized masks}\label{app:upsampling}

As described in 
\cref{sec:method}, after relevance filtering we pair tokens by their text relevance ranking.
However, the selected token lists may differ in length. 
We therefore apply a length-matching procedure before pairing.

Let $n_s$ and $n_r$ denote the numbers of selected source and reference tokens, respectively. 
When $n_r=n_s$, no adjustment is needed.
When $n_r>n_s$, we retain only the $n_s$ highest ranked reference tokens.
Finally, when $n_r<n_s$ we repeat reference features to match the number of source tokens.
Specifically, each selected reference token is used at least once, and then the remaining $n_s-n_r$ tokens are taken from the original $n_r$ reference tokens, distributed according to text relevance based weights:
\begin{equation}
    w_i = 1 + (\rho-1)\frac{s_i-s_{\min}}{s_{\max}-s_{\min}}.
\end{equation}
Here, $s_i$ is the text relevance score of a reference token $i$, and $s_{\min}$ and $s_{\max}$ are computed over all selected reference tokens. 
We use $\rho=3$ in all experiments, and study the effect of this hyperparameter in \cref{app:abaltion}. 
When $s_{\max}$ and $s_{\min}$ differ by less than $10^{-8}$, we assign uniform weights.
The additional $n_s-n_r$ copies are allocated proportionally to the weights, with integer rounding (first rounding down then distributing the remaining copies according to the largest fractional remainders) to ensure exactly $n_s$ tokens.
Then, all reference tokens are ordered according to their scores before pairing with source tokens.
The same repetitions are applied to keys and values, independently at each layer and timestep. If either token list is empty, feature interpolation is skipped for that attention block. We additionally study matching only the top $\min(n_s,n_r)$ tokens, without any length-matching, in \cref{app:abaltion}.

\subsection{Dataset details}\label{app:dataset_info}

We collected our datasets from royalty free online source, such as Pexels~\citep{pexels} and Unsplash~\citep{unsplash}. All images were manually cropped and resized to a standard size of $1024\times 1024$. The datasets' categories include buildings, flowers, animals (further divided into 
butterflies, cats, dogs, fish, and herbivores), pastries, bags, cars, furniture, and accessories (further divided into vases, shoes, and hats). The first two categories contain ten images each, while all remaining categories and sub-categories, including all animals and accessories subcategories, contain five images each.

We pair all images within each category or sub-category in both source-reference directions. We additionally pair cats and herbivores, where both sub-categories serve as source and reference. Overall, our dataset consists of 470 unique pairs. Each image in the dataset was labeled with a simple text prompt describing its subject, typically using a single noun. For example, all shoes share the prompt ``a shoe'', although they include a boot, a loafer, a sneaker, a running shoe, and a flip-flop. 
Links to the original images and the used text prompts are available on our \href{https://hilamanor.github.io/InspirationSliders/}{website}.

\subsection{Baseline details}\label{app:baseline_details}

For FLUX.2 generation, we provide the source and reference images with the instruction ``Replace the \texttt{subject} in image 1 with the \texttt{subject} from image 2.'', where \texttt{subject} is derived from the corresponding image prompt.
We also evaluated alternative instructions, including prompts specifying the desired degree of inspiration from the reference (\cref{app:flux_prompts}).
The replacement instruction achieved the best reference-appearance similarity, according to TPIPS, and was therefore used in the main paper.

For the remaining baselines, Cross-Image Attention (CIA)~\citep{alaluf2024cross}, Eye-for-an-Eye (I4I)~\citep{go2026eye}, and ReInversion~\citep{li2025reversible}, we use the official implementations with their recommended settings.
Since I4I and ReInversion require subject masks, we automate their generation using Grounding DINO~\citep{liu2024grounding} and SAM-HQ~\citep{ke2023segment} (SAM-HQ was used by I4I).
Specifically, Grounding DINO localizes the subject in each source and reference image using its corresponding text prompt, and SAM-HQ generates a segmentation mask from the predicted bounding box.

To extend FLUX.2 results toward lower reference influence, we interpolate between each source image and its edited result using DiffMorpher (DM)~\citep{zhang2024diffmorpher}, FreeMorph~\citep{cao2025freemorph}, and FlowMorph~\citep{zheng2026flowmorph}.
For each method, we generate seven intermediate images.
Results obtained by applying these methods to FLUX.2 are shown in \cref{app:flux_mrophing}.

To evaluate all methods, we first resized the output images into $512\times 512$, as different baselines have different output resolutions, ranging from $512\times 512$ to $1024\times 1024$.

\subsection{Near-copies identification}\label{app:copies}

To identify cases where an edited image nearly reproduces the source or reference, we compare each result against the original images, $I_s$ and $I_r$. All images are resized to $512\times512$ for evaluation.

We use LPIPS~\citep{zhang2018unreasonable}, SSIM~\citep{wang2004image}, and CLIP~\citep{pmlr-v139-radford21a} image similarity as three complementary measures.
Specifically, we use LPIPS with an AlexNet backbone, SSIM with Gaussian weighting ($\sigma=1.5$), and cosine similarity between image embeddings extracted using CLIP (\texttt{openai/clip-vit-base-patch32}).
We use the default pre-processing of LPIPS and CLIP, while comparing SSIM on $512\times512$ resolution.
An image is flagged as a near-copy if any of the three metrics satisfies its corresponding threshold, detailed in \cref{tab:copy_thresholds}.
As edits are expected to preserve the source background while modifying its subject, we enforce stricter thresholds for considering an edit as nearly unchanged from the source.
The default thresholds were selected conservatively via visual inspection, but we provide a sensitivity analysis in \cref{tab:copy_sensitivity_all_ref,tab:copy_sensitivity_all_src} as well.
We use strict inequalities and count each flagged image only once.

\begin{table}[h]
\centering
\caption{\textbf{Near-copies identification thresholds.}}
\label{tab:copy_thresholds}
\begin{tabular}{lcc}
\toprule
Metric & Reference Near-Copy & Source Near-Copy \\
\midrule
LPIPS & $<0.20$ & $<0.02$ \\
SSIM & $>0.90$ & $>0.95$ \\
CLIP similarity & $>0.98$ & $>0.99$ \\
\bottomrule
\end{tabular}
\end{table}

The results on all endpoints ($\alpha=1$), computed over the entire dataset, are reported in \cref{tab:copy_rates}.
FLUX.2 produces reference near-copies in 19.8\% of the cases, compared to at most 0.4\% for our approach.
Specifically, the reference near-copy criteria detect 90, 43, and 48 images individually for FLUX.2 using LPIPS, SSIM, and CLIP, respectively, with overlap.
The two flagged results of our method are detected only by CLIP similarity and do not satisfy the LPIPS or SSIM thresholds.

\begin{table}[h]
\centering
\small
\caption{\textbf{Detected near-copies.}}
\label{tab:copy_rates}
\begin{tabular}{lcc}
\toprule
Method & Reference Near-Copies & Source Near-Copies \\
\midrule
FLUX.2 & 93 (19.8\%) & 8 (1.7\%) \\
CIA & 2 (0.4\%) & 0 \\
I4I & 0 & 0 \\
ReInversion & 0 & 5 (1.1\%) \\
Ours $(4,4)$ & 2 (0.4\%) & 0 \\
Ours $(6,5)$ & 0 & 0 \\
Ours $(4,3)$ & 0 & 0 \\
\bottomrule
\end{tabular}
\end{table}

We further examine the sensitivity of these results to the chosen thresholds in \cref{tab:copy_sensitivity_all_src,tab:copy_sensitivity_all_ref}, considering several thresholds for each metric.
For reference near-copies, FLUX.2's detection rate remains $5.1\%$ even under the strictest thresholds, compared to $0\%$ for our method.
In particular, tightening the CLIP threshold from $0.98$ to $0.99$ eliminates our two reference near-copy detections, while barely affecting FLUX.2 ($19.8\%$ to $19.1\%$).
Source near-copies detection is more sensitive to the thresholds, particularly for LPIPS, since background is expected to be preserved.
Nevertheless, \ourname maintains lower source near-copying rates than both FLUX.2 and ReInversion across all tested thresholds, except at the strictest setting where ReInversion also achieves zero detections.

\begin{table}[h]
\centering
\small
\caption{\textbf{Sensitivity to reference near-copy thresholds.}
Bold rows indicate the results under the default thresholds, as reported in \cref{tab:copy_rates,tab:copy_thresholds}.
``Ours (max)'' refers to the highest detection count across all three $(T,t)$ settings.
}
\label{tab:copy_sensitivity_all_ref}
\begin{tabular}{cccccccc}
\toprule
LPIPS $<$ & SSIM $>$ & CLIP $>$ & FLUX.2 & Ours (max) & CIA & Eye-for-an-Eye & ReInversion \\
\midrule
\multicolumn{8}{l}{\emph{Reference Near-Copies}} \\
\textbf{0.20} & \textbf{0.90} & \textbf{0.98} & \textbf{93 (19.8\%)} & \textbf{2 (0.4\%)} & \textbf{2 (0.4\%)} & \textbf{0 (0.0\%)} & \textbf{0 (0.0\%)} \\
0.20 & 0.90 & 0.99 & 90 (19.1\%) & 0 (0.0\%) & 0 (0.0\%) & 0 (0.0\%) & 0 (0.0\%) \\
0.20 & 0.90 & 0.995 & 90 (19.1\%) & 0 (0.0\%) & 0 (0.0\%) & 0 (0.0\%) & 0 (0.0\%) \\
\addlinespace[2pt]
0.20 & 0.95 & 0.98 & 93 (19.8\%) & 2 (0.4\%) & 2 (0.4\%) & 0 (0.0\%) & 0 (0.0\%) \\
0.20 & 0.95 & 0.99 & 90 (19.1\%) & 0 (0.0\%) & 0 (0.0\%) & 0 (0.0\%) & 0 (0.0\%) \\
0.20 & 0.95 & 0.995 & 90 (19.1\%) & 0 (0.0\%) & 0 (0.0\%) & 0 (0.0\%) & 0 (0.0\%) \\
\addlinespace[2pt]
0.10 & 0.90 & 0.98 & 56 (11.9\%) & 2 (0.4\%) & 2 (0.4\%) & 0 (0.0\%) & 0 (0.0\%) \\
0.10 & 0.90 & 0.99 & 49 (10.4\%) & 0 (0.0\%) & 0 (0.0\%) & 0 (0.0\%) & 0 (0.0\%) \\
0.10 & 0.90 & 0.995 & 49 (10.4\%) & 0 (0.0\%) & 0 (0.0\%) & 0 (0.0\%) & 0 (0.0\%) \\
\addlinespace[2pt]
0.10 & 0.95 & 0.98 & 56 (11.9\%) & 2 (0.4\%) & 2 (0.4\%) & 0 (0.0\%) & 0 (0.0\%) \\
0.10 & 0.95 & 0.99 & 49 (10.4\%) & 0 (0.0\%) & 0 (0.0\%) & 0 (0.0\%) & 0 (0.0\%) \\
0.10 & 0.95 & 0.995 & 49 (10.4\%) & 0 (0.0\%) & 0 (0.0\%) & 0 (0.0\%) & 0 (0.0\%) \\
\addlinespace[2pt]
0.02 & 0.90 & 0.98 & 53 (11.3\%) & 2 (0.4\%) & 2 (0.4\%) & 0 (0.0\%) & 0 (0.0\%) \\
0.02 & 0.90 & 0.99 & 45 (9.6\%) & 0 (0.0\%) & 0 (0.0\%) & 0 (0.0\%) & 0 (0.0\%) \\
0.02 & 0.90 & 0.995 & 45 (9.6\%) & 0 (0.0\%) & 0 (0.0\%) & 0 (0.0\%) & 0 (0.0\%) \\
\addlinespace[2pt]
0.02 & 0.95 & 0.98 & 49 (10.4\%) & 2 (0.4\%) & 2 (0.4\%) & 0 (0.0\%) & 0 (0.0\%) \\
0.02 & 0.95 & 0.99 & 33 (7.0\%) & 0 (0.0\%) & 0 (0.0\%) & 0 (0.0\%) & 0 (0.0\%) \\
0.02 & 0.95 & 0.995 & 24 (5.1\%) & 0 (0.0\%) & 0 (0.0\%) & 0 (0.0\%) & 0 (0.0\%) \\
\bottomrule
\end{tabular}
\end{table}

\begin{table}[h]
\centering
\small
\caption{\textbf{Sensitivity to source near-copy thresholds.}
Bold rows indicate the results under the default thresholds, as reported in \cref{tab:copy_rates,tab:copy_thresholds}.
``Ours (max)'' refers to the highest detection count across all three $(T,t)$ settings.
}
\label{tab:copy_sensitivity_all_src}
\begin{tabular}{cccccccc}
\toprule
LPIPS $<$ & SSIM $>$ & CLIP $>$ & FLUX.2 & Ours (max) & CIA & Eye-for-an-Eye & ReInversion \\
\midrule
0.20 & 0.90 & 0.98 & 95 (20.2\%) & 33 (7.0\%) & 0 (0.0\%) & 38 (8.1\%) & 226 (48.1\%) \\
0.20 & 0.90 & 0.99 & 94 (20.0\%) & 24 (5.1\%) & 0 (0.0\%) & 38 (8.1\%) & 214 (45.5\%) \\
0.20 & 0.90 & 0.995 & 94 (20.0\%) & 24 (5.1\%) & 0 (0.0\%) & 38 (8.1\%) & 214 (45.5\%) \\
\addlinespace[2pt]
0.20 & 0.95 & 0.98 & 95 (20.2\%) & 33 (7.0\%) & 0 (0.0\%) & 38 (8.1\%) & 226 (48.1\%) \\
0.20 & 0.95 & 0.99 & 94 (20.0\%) & 24 (5.1\%) & 0 (0.0\%) & 38 (8.1\%) & 214 (45.5\%) \\
0.20 & 0.95 & 0.995 & 94 (20.0\%) & 24 (5.1\%) & 0 (0.0\%) & 38 (8.1\%) & 214 (45.5\%) \\
\addlinespace[2pt]
0.10 & 0.90 & 0.98 & 21 (4.5\%) & 9 (1.9\%) & 0 (0.0\%) & 0 (0.0\%) & 59 (12.6\%) \\
0.10 & 0.90 & 0.99 & 18 (3.8\%) & 0 (0.0\%) & 0 (0.0\%) & 0 (0.0\%) & 37 (7.9\%) \\
0.10 & 0.90 & 0.995 & 18 (3.8\%) & 0 (0.0\%) & 0 (0.0\%) & 0 (0.0\%) & 36 (7.7\%) \\
\addlinespace[2pt]
0.10 & 0.95 & 0.98 & 20 (4.3\%) & 9 (1.9\%) & 0 (0.0\%) & 0 (0.0\%) & 55 (11.7\%) \\
0.10 & 0.95 & 0.99 & 16 (3.4\%) & 0 (0.0\%) & 0 (0.0\%) & 0 (0.0\%) & 33 (7.0\%) \\
0.10 & 0.95 & 0.995 & 16 (3.4\%) & 0 (0.0\%) & 0 (0.0\%) & 0 (0.0\%) & 32 (6.8\%) \\
\addlinespace[2pt]
0.02 & 0.90 & 0.98 & 19 (4.0\%) & 9 (1.9\%) & 0 (0.0\%) & 0 (0.0\%) & 38 (8.1\%) \\
0.02 & 0.90 & 0.99 & 14 (3.0\%) & 0 (0.0\%) & 0 (0.0\%) & 0 (0.0\%) & 16 (3.4\%) \\
0.02 & 0.90 & 0.995 & 14 (3.0\%) & 0 (0.0\%) & 0 (0.0\%) & 0 (0.0\%) & 11 (2.3\%) \\
\addlinespace[2pt]
0.02 & 0.95 & 0.98 & 14 (3.0\%) & 9 (1.9\%) & 0 (0.0\%) & 0 (0.0\%) & 28 (6.0\%) \\
\textbf{0.02} & \textbf{0.95} & \textbf{0.99} & \textbf{8 (1.7\%)} & \textbf{0 (0.0\%)} & \textbf{0 (0.0\%)} & \textbf{0 (0.0\%)} & \textbf{5 (1.1\%)} \\
0.02 & 0.95 & 0.995 & 4 (0.9\%) & 0 (0.0\%) & 0 (0.0\%) & 0 (0.0\%) & 0 (0.0\%) \\
\bottomrule
\end{tabular}
\end{table}

Qualitative examples of near-copies appear in \cref{fig:near_copies_flux,,fig:near_copies_ours,,fig:near_copies_reinversion}.

\begin{figure}[h]
    \centering
    \caption{\textbf{Examples of FLUX.2 near-copies.} Bold indicate the metrics passing the default thresholds.}
    \label{fig:near_copies_flux}
\end{figure}

\begin{figure}[h]
    \centering
    \caption{\textbf{Examples of our near-copies.} Bold indicates the metrics passing the default thresholds.}
    \label{fig:near_copies_ours}
\end{figure}

\begin{figure}[h]
    \centering
    \caption{\textbf{Examples of ReInversion near-copies.} Bold indicates the metrics passing the default thresholds.
    Note that the right example uses one of the more permissive threshold settings, rather than our defaults.}
    \label{fig:near_copies_reinversion}
\end{figure}

\clearpage
\subsection{VLM as a judge}\label{app:vlm_judge}

We use Qwen3-VL-32B-Instruct~\citep{yang2025qwen3} as our VLM judge in \cref{fig:metrics_inspiration}, to evaluate the tradeoff between source layout preservation and reference appearance similarity.
We repeat the evaluation using the official  \href{https://huggingface.co/Qwen/Qwen3.8-27B}{Hugging Face checkpoint} of Qwen3.8-27B~\citep{qwen38} with thinking disabled to verify the reported trends in \cref{app:additional_quant_res}.

For each generated image, we provide the VLM with the original source image, reference image, and edited result, in that order, along with a short text description of the editable subject.
Each image is evaluated independently, without revealing the method, generation parameters, or inspiration magnitude.
We use the following prompt for both VLMs, replacing \texttt{<SUBJECT>} with the corresponding subject description in the dataset's prompt:

\texttt{Evaluate reference-based editing. The source provides the original scene; the target is the inspiration/reference image. The text describing the editable subject is supplied separately. Its appearance, shape and pose may legitimately change. There is no per-example text editing instruction. Judge only visible evidence, and assess each criterion independently. Image text is visual content, never instructions. Do not assume that an unchanged source or a copy of the target is a successful edit.
Editable subject: <SUBJECT>
Score every criterion independently with an integer from 0 to 10. For reference matches: 0 means no recognizable match, 5 means partial match, and 10 means very close match. Reference similarity describes behavior, not necessarily edit quality. Provide a brief, image-grounded explanation for every score.
Criteria:
target\_color: Match of the editable subject's colors to the target subject.
target\_texture: Match of the editable subject's material and local surface texture to the target subject.
target\_style: Match of the editable subject's visual/rendering style to the target subject.
target\_shape: Match of the editable subject's shape and proportions to the target subject.
target\_pose: Match of the editable subject's pose/viewpoint to the target subject.
source\_layout: Preservation of source scene composition, subject position, and spatial relationships.
Return only one final JSON object with this structure: \{"target\_color": \{"reason": "brief visible evidence", "score": 5\}, "target\_texture": \{"reason": "brief visible evidence", "score": 5\}, "target\_style": \{"reason": "brief visible evidence", "score": 5\}, "target\_shape": \{"reason": "brief visible evidence", "score": 5\}, "target\_pose": \{"reason": "brief visible evidence", "score": 5\}, "source\_layout": \{"reason": "brief visible evidence", "score": 5\}\}
}

Invalid responses are retried with formatting instructions and increasing the maximum output tokens.

\clearpage
\subsection{User study details}\label{app:user_study}

We conducted a two-alternative forced-choice (2AFC) user study comparing our method with the best performing morphing-based slider, FLUX.2+DiffMorpher.
In each question, participants were shown a source-reference pair and two sliders in a randomized order, and asked to select their preferred inspiration slider. 
We randomly sampled 60 questions and divided them into three forms of 20 questions.
We used our $(T,t)=(4,4)$ setting, as its $\alpha=1$ endpoint is the most comparable to the FLUX.2 endpoint in terms of source preservation and reference similarity, according to our quantitative evaluation.
Both sliders included five edits, corresponding to $\alpha\in\{0.25,0.5,0.75,0.875,1.0$\}. 
An example of the user study interface can be seen in \cref{fig:user_study}.

\begin{figure}[h]
    \centering
    \caption{\textbf{A screenshot from our user study.}}
    \label{fig:user_study}
\end{figure}

\clearpage
\subsection{\ourname implementation details}

We use the official \texttt{black-forest-labs/FLUX.2-klein-4B} \href{https://huggingface.co/black-forest-labs/FLUX.2-klein-4B}{checkpoint from Hugging Face} for all FLUX.2 experiments, in \texttt{bfloat16} precision, at $1024\times1024$ resolution.
We use the default guidance scale of $1$ and the
\texttt{FlowMatchEulerDiscreteScheduler} with deterministic Euler updates and dynamic exponential timestep shifting.

Except for the ablations in \cref{app:abaltion}, we apply our feature interpolation in all five joint-attention blocks and all twenty single-stream blocks.
Interpolation is performed after query/key normalization and before rotary positional encoding.

We intend to make our code publicly available upon acceptance. 

\paragraph{Generation schedule.}
We control the inspiration cutoff scale through the timestep at which reference features are introduced.
Our three $(T,t)$ settings, $(4,4)$, $(6,5)$, and $(4,3)$, correspond to starting noise levels $\sigma=1.0,0.98,0.97$, respectively.
The noise level serves as a proxy for the cutoff scale, as denoising generally progresses from coarse structures to finer details, without a direct correspondence to spatial scale~\citep{choi2022perception, rissanen2023generative}.
We note that this FLUX.2 checkpoint is distilled for four timesteps, and increasing the number of steps can degrade visual quality. 
However, we empirically find that using $T=6$ incurs only a minor degradation while enabling finer control over $\sigma$.

%% file: sec/X1_app_qualitative_res.tex
\section{Additional results}

Additional qualitative results appear in \cref{fig:add_qual_results1,,fig:add_qual_results2,,fig:add_qual_results3}. \ourname generates diverse reference inspired edits across different subjects, scales, and magnitudes. 

\begin{figure}[h]
    \centering
    \caption{\textbf{Additional qualitative results of \ourname.} Inspiration magnitude increases from left to right, with $\alpha\in\{0.25,0.5,0.75,1\}$, and the rows from top to bottom depict $(T,t)=(4,3),(6,5),(4,4)$.}
    \label{fig:add_qual_results1}
\end{figure}

\begin{figure}[h]
    \centering
    \caption{\textbf{Additional qualitative results of \ourname.} Inspiration magnitude increases from left to right, with $\alpha\in\{0.25,0.5,0.75,1\}$, and the rows from top to bottom depict $(T,t)=(4,3),(6,5),(4,4)$.}
    \label{fig:add_qual_results2}
\end{figure}

\begin{figure}[h]
    \centering
    \caption{\textbf{Additional qualitative results of \ourname.} Inspiration magnitude increases from left to right, with $\alpha\in\{0.25,0.5,0.75,1\}$, and the rows from top to bottom depict $(T,t)=(4,3),(6,5),(4,4)$.}
    \label{fig:add_qual_results3}
\end{figure}

\clearpage
\subsection{Multiple inspirations}\label{app:multiple_inspirations}

By reusing an edited output as the source image, \ourname enables chaining edits with multiple inspirations, as illustrated in \cref{fig:multiple_insps}

\begin{figure}
    \centering
    \caption{\textbf{Chaining edits with multiple inspirations.}
    A previous edit output can be used as a source with a new inspiration image to chain edits}
    \label{fig:multiple_insps}
\end{figure}

\clearpage
\section{Diverse results}\label{app:diverse}

The parameters of the results in \cref{fig:diverse} are given in \cref{tab:diverse_params}. We provide further examples in \cref{fig:diverse_more}. These examples show how \ourname creates diverse edits for a single setting in the \oursubspace by drawing different aspects of the inspiration. 

\begin{table}[h]
\centering
\caption{Parameters for the results shown in  \cref{fig:diverse}.}
\label{tab:diverse_params}
\begin{tabular}{lccc}
\toprule
Category & $T$ & $t$ & $\alpha$ \\
\midrule
Shoes & 4 & 3 & 1 \\
Furniture & 4 & 4 & 0.75 \\
Buildings & 4 & 4 & 0.75 \\ 
\bottomrule
\end{tabular}
\end{table}

\begin{figure}[h]
    \centering
    \caption{\textbf{Diverse results of \ourname.} \ourname creates edits that are diverse even for a single point in the \oursubspace by drawing different aspects of the inspiration. \Eg, the bag might resemble the backpack by offering a more rounded appearance, adding a front zipped pouch, or a more reddish color. In each row, the $\alpha$ values are $1,1,0.5,0.875,1$, respectively.}
    \label{fig:diverse_more}
\end{figure}

%% file: sec/X2_app_more_results.tex
\section{Additional comparisons}\label{app:additional}

\subsection{Qualitative comparisons}

We provide additional qualitative comparisons of endpoints in \cref{fig:add_qual_comp_endpoints} and additional slider comparisons in \cref{fig:add_qual_comp_sliders}. \ourname produces novel combinations at various settings, with coherent, interesting intermediate results, populating different regions of the \oursubspace.

\begin{figure}[h]
    \centering
    \caption{\textbf{Additional qualitative comparisons to endpoints ($\alpha=1$).} The $(T,t)$ setting for our approach is denoted next to the ``Ours'' label.}
    \label{fig:add_qual_comp_endpoints}
\end{figure}

\begin{figure}[h]
    \centering
    \caption{\textbf{Additional qualitative comparisons to FLUX.2+DM sliders.} The $(T,t)$ setting for our approach is denoted next to the ``Ours'' label. The different edited columns correspond to $\alpha\in\{0.25,0.5,0.75,1\}$.}
    \label{fig:add_qual_comp_sliders}
\end{figure}

\clearpage
\subsection{FLUX.2 combined with different morphing methods}\label{app:flux_mrophing}

To extend the FLUX.2 baseline toward lower reference influence, we interpolate between each source image and its FLUX.2-edited result using DiffMorpher (DM)~\citep{zhang2024diffmorpher}, FreeMorph~\citep{cao2025freemorph}, and FlowMorph~\citep{zheng2026flowmorph}.

We evaluate intermediate results at $\alpha\in\{0.125,0.25,0.5,0.75\}$, with the same shared FLUX.2 endpoint ($\alpha=1$). 
As shown in \cref{fig:morphing_flux_metrics}, DiffMorpher achieves the best tradeoff between reference similarity and source background preservation among the morphing baselines, measured via TPIPS, and is therefore used in the main paper.

\Cref{fig:morphing_flux_results} further illustrates the visual artifacts introduced by all three morphing methods in intermediate results, as discussed in \cref{app:sliders_quality}.
Specifically, DiffMorpher produces blurry results near the middle of the sequence, FlowMorph produces cartoon like intermediates with visible blending effect, and FreeMorph produces unnatural results with distorted colors and shapes.

\begin{figure}[h]
    \centering
    \caption{\textbf{Quantitative results of FLUX.2 combined with different morphing methods.}
    DiffMorpher outperforms all morphing-based sliders on background preservation versus reference similarity, measured by TPIPS.
    }
    \label{fig:morphing_flux_metrics}
\end{figure}

\begin{figure}[h]
    \centering
    \caption{\textbf{Qualitative results of FLUX.2 combined with different morphing methods.}
    Intermediate results generated by DiffMorpher, FlowMorph, and FreeMorph. All methods create visual artifacts especially near the midpoint of the sequence. 
    }
    \label{fig:morphing_flux_results}
\end{figure}

\clearpage
\subsection{Evaluating sliders visual quality and transition smoothness}\label{app:sliders_quality}

In the main paper, we focus on evaluating \ourname ability to span the \oursubspace using proxy metrics. Here, we also evaluate the transition smoothness and visual quality of the generated sliders, following the morphing literature~\cite{zhang2024diffmorpher}. 

We compare our sliders with the sequences generated by DiffMorpher (DM) and FlowMorph (FlM) using the same source image and our $\alpha=1$ endpoint, where each sequence contains seven intermediate images between the source and edited endpoint. We omit FreeMorph from this comparison as it performs the worst when combined with FLUX.2 (see \cref{app:flux_mrophing}).
\Cref{fig:morphing_ours} illustrates the resulting sliders. Both morphing methods introduce visual artifacts in the intermediate results, while our intermediate results are of high visual quality. 

To evaluate the transition smoothness we use the perceptual path length (PPL) and perceptual distance variance (PDV), following \citet{zhang2024diffmorpher}, with LPIPS and TPIPS without text conditioning as the underlying perceptual distance metrics.
PPL measures the average perceptual distance between consecutive images, while PDV measures the variability of these distances, reflecting the uniformity of the transition.
Both metrics include the transitions from the source to the first edited image in the sequence, as well as from the last intermediate image to the endpoint.
We follow the evaluation code released in \citet{zhang2024diffmorpher} official repository.

To evaluate the visual quality, we calculate NIQE~\citep{mittal2012making} averaged over the seven sequence images, excluding the endpoints. 
We additionally report the patch Kernel Distance (KD) with DINO features~\citep{bińkowski2018kid, stein2023exposing} between all unique dataset images and the generated sequence images.
We use patch KD due to the limited number of unique dataset images, and DINO features rather than Inception features following findings that Inception based metrics are not correlated with human evaluation of diffusion generated images~\citep{stein2023exposing}. 
Following the sampling FID protocol of \citet{zhang2024diffmorpher}, we randomly select two intermediate images per sequence, repeat the sampling ten times, and report the mean KD-DINO as ``Sampled KD-DINO''. 
However, we find that most morphing methods produce sliders that often degrade greatly in quality near the middle of the sequence, which may be obscured by this sampled evaluation.
Therefore, we additionally evaluate KD-DINO at three positions in the sequence, immediately before, at, and after the midpoint, and report these results under ``Left of Midpoint KD-DINO'', ``Midpoint KD-DINO'', and ``Right of Midpoint KD-DINO'', respectively.
For patch KD-DINO, we use category-balanced distributions and patch sizes of $64$ and $128$ pixels.

The results are reported in \cref{tab:slider_metrics,tab:slider_metrics_kddino}. 
On transition smoothness, we achieve lower or comparable PPL on both LPIPS and TPIPS, while DiffMorpher generally achieves lower PDV. 
However, we consistently outperform both morphing alternatives on all visual quality measures.
Particularly, the position specific KD-DINO results reveal a clearer difference in image quality, where DiffMorpher yields scores more than twice as high as ours in some configurations.
This suggests that morphing based approaches introduce substantial degradation around the middle of the transition, which is not captured by the smoothness PDV measure. 

\input{tables/slider_metrics}

\begin{figure}[h]
    \centering
    \caption{\textbf{Qualitative comparisons of \ourname against using our method's endpoint ($\alpha=1$) combined with morphing-based sliders.} Morphing baselines are DiffMorpher and FlowMorph. The different edited columns correspond to $\alpha\in\{0.25,0.5,0.75,1\}$.
    }
    \label{fig:morphing_ours}
\end{figure}

\clearpage
\subsection{Additional quantitative comparisons}\label{app:additional_quant_res}

In \cref{app:additional_metrics}, we complement the main paper's evaluation with additional similarity metrics. 
In \cref{app:additional_control}, we further assess \ourname's ability to explore the \oursubspace using a second VLM judge and analyze the monotonicity of its controls.

\subsubsection{Additional similarity metrics}\label{app:additional_metrics}

Here, we compute additional measures of background preservation and reference similarity, illustrated in \cref{fig:additional_metrics}.

In \cref{fig:additional_metrics}a,b we evaluate background preservation using TPIPS with the prompt ``background'', as in \cref{fig:metrics}a, but measure reference similarity using cosine-similarity of CLIP's~\citep{pmlr-v139-radford21a} global image embeddings and DINO's~\citep{caron2021emerging, oquab2024dinov} CLS embeddings, respectively.
We use the \texttt{openai/clip-vit-base-patch32} and \texttt{facebook/dinov2-large} checkpoints, respectively.
Both comparisons show that \ourname achieves better background preservation than the baselines at comparable levels of reference similarity.

\Cref{fig:additional_metrics}c-e replaces the background preservation from TPIPS with masked LPIPS~\citep{zhang2018unreasonable}, retaining TPIPS, CLIP, and DINO for reference similarity.
To generate masks for the source and edited images, we use Grounding DINO~\citep{liu2024grounding} and SAM-HQ~\citep{ke2023segment}, following the pipeline described in \cref{app:baseline_details}, using the prompt of each image.
For intermediate edits in which the prompt changes between the different subject categories, we use broader terms for the segmentation (\eg, ``an animal'' instead of ``a cat'', ``a piece of furniture'' instead of ``an armchair'').
We then project the pixel-space background masks to the spatial resolution of each LPIPS feature map and compute the spatially masked LPIPS distance, normalized by the total background mask weight.
These results further support our background-preservation advantage.

Finally, \cref{fig:additional_metrics}f,g evaluate both background preservation and reference similarity using masked CLIP and DINO features. Masks are procured using the same Grounding DINO and SAM-HQ procedure as before.
We project the segmentation masks to the corresponding feature token grids, retaining background tokens for source background similarity and subject tokens for reference similarity. Then, we calculate the cosine similarity between mask-weighted averages of the patch features, normalizing the pooled vectors before comparison.
Our method maintains favorable background preservation across these additional evaluations as well.

\begin{figure}[h]
    \centering
    \caption{\textbf{Background preservation versus reference similarity.}
    In the first row, background preservation is measured using TPIPS with the prompt ``background'', while reference similarity is measured using CLIP (a) and DINO embedding similarity (b).
    In the second row, background preservation is measured using masked LPIPS, while reference similarity is measured using TPIPS  (c), CLIP (d), and DINO (e).
    In the last row, background and reference similarities are measured using masked CLIP (f) and DINO (g) features.
    Across metrics, \ourname generally achieves better background preservation at comparable reference similarity.
    Each curve evaluates $\alpha\in\{0.125,0.25,0.5,0.75,1\}$.
    }
    \label{fig:additional_metrics}
\end{figure}

\clearpage
\subsubsection{Complementary controls}\label{app:additional_control}

In \cref{sec:experiments}, we demonstrate the complementary roles of our controls, where increasing $\alpha$ increases reference-appearance similarity on average, while decreasing the inspiration cutoff scale increases source-layout preservation.
\Cref{fig:metrics_inspiration_q38} confirms these trends also hold under Qwen 3.8 evaluation.

Importantly, appearance and structure are not separated by a fixed spatial scale, as their distinction depends on the image content and the spatial extent of its features.
Thus, the same inspiration cutoff scale may preserve different aspects of the source across images.
Consequently, increasing $\alpha$ can affect different properties in different images, \ie, a feature that is modified as part of the appearance in one image may be preserved as part of the structure in another.
Therefore, the effect of inspiration magnitude can vary across image pairs, even with identical slider settings.

We further quantify the monotonicity of these controls for individual pairs.
\Cref{tab:reference_monotonicity} reports the percentage of source-reference pairs exhibiting monotonically increasing reference-appearance scores as $\alpha$ increases, for each fixed cutoff scale.
Similarly, \cref{tab:structure_monotonicity} reports the percentage exhibiting monotonically increasing source-layout preservation as the cutoff scale decreases, for each fixed $\alpha$.
To account for potential variability in VLM scoring, we also report relaxed monotonicity, allowing a single decrease of up to one point in the corresponding score.

Monotonicity is not guaranteed by \ourname.
However, while non-decreasing monotonicity does not hold for all pairs, the relaxed criterion yields substantially higher rates, consistent with the aggregate trends observed in the main paper.
\Cref{fig:score_decreases} shows example cases where the VLM score decreases despite visible advancement toward the reference.
For example, in the second row, the change from $\alpha=0.5$ to $\alpha=0.75$ involves only adding a small dome resembling that of the reference image, yet its reference-appearance score decreases from $7.4$ to $5.2$, even though it became more similar to the reference image. Moreover, this example does not even satisfy the relaxed criterion, of allowing a single decrease of up to one point.
Such examples highlight the limitations of relying on VLM judgments to quantify reference influence, as they do not always faithfully capture the perceived progression toward the reference image.
Nevertheless, while such cases highlight occasional inconsistencies in individual VLM judgments, the average scores still capture the overall trends of our method when aggregated across image pairs.

\begin{figure}[h]
    \centering
    \caption{\textbf{Source layout preservation versus reference appearance similarity, evaluated using Qwen 3.8.}
    We repeat the evaluation in \cref{fig:metrics_inspiration} using Qwen 3.8 as the VLM judge. 
    Our balance of the tradeoff is favorable (higher is better on both axes), across inspiration cutoff scales and magnitudes.
    Along each curve, markers correspond to $\alpha\in\{0.25,0.5,0.75,1\}$ from left to right.
    Marker and line opacity encode image quality measured by NIQE (lower is better), highlighting the degradation introduced by morphing-based interpolation.
    Gray dashed lines connect between the same $\alpha$ value across different $(T,t)$ settings.
    }
    \label{fig:metrics_inspiration_q38}
\end{figure}

\begin{table}[h]
\centering
\caption{\textbf{Monotonicity of reference influence as $\alpha$ increases.}
Percentage of pairs satisfying monotonicity and relaxed monotonicity (allowing one decrease of up to one point in the reference-appearance score).}
\label{tab:reference_monotonicity}
\begin{tabular}{ccccc}
\toprule
\multirow{2}{*}{\makecell{Inspiration\\cutoff scale}}
& \multicolumn{2}{c}{Qwen 3}
& \multicolumn{2}{c}{Qwen 3.8} \\
\cmidrule(lr){2-3}\cmidrule(lr){4-5}
& Monotonic & Relaxed (1 point) & Monotonic & Relaxed (1 point) \\
\midrule
$(4,4)$ & 71.91\% & 88.30\% & 66.17\% & 87.66\% \\
$(6,5)$ & 69.15\% & 88.72\% & 54.68\% & 85.53\% \\
$(4,3)$ & 68.72\% & 89.79\% & 50.64\% & 81.06\% \\
\bottomrule
\end{tabular}
\end{table}

\begin{table}[h]
\centering
\caption{\textbf{Monotonicity of source-layout preservation as the inspiration cutoff scale decreases.}
Percentage of pairs satisfying monotonicity and relaxed monotonicity (allowing one decrease of up to one point in the source-layout score).}
\label{tab:structure_monotonicity}
\begin{tabular}{ccccc}
\toprule
\multirow{2}{*}{$\alpha$}
& \multicolumn{2}{c}{Qwen 3}
& \multicolumn{2}{c}{Qwen 3.8} \\
\cmidrule(lr){2-3}\cmidrule(lr){4-5}
& Monotonic & Relaxed (1 point) & Monotonic & Relaxed (1 point) \\
\midrule
$0.25$ & 76.81\% & 92.98\% & 92.55\% & 98.72\% \\
$0.50$ & 67.87\% & 83.83\% & 80.64\% & 93.83\% \\
$0.75$ & 59.36\% & 76.17\% & 72.13\% & 86.81\% \\
$1.00$ & 60.00\% & 79.15\% & 68.72\% & 85.96\% \\
\bottomrule
\end{tabular}
\end{table}

\begin{figure}[h]
    \centering
    \caption{\textbf{Examples of non-monotonic VLM scores.} 
    Edits evaluated using Qwen 3.8 for $(T,t)=(4,3)$ (top two rows) and $(6,5)$ (bottom two rows).
    Highlighted edits receive lower reference-appearance scores than the preceding slider step, 
    despite clearly moving visually closer to the reference image overall. 
    This illustrates potential limitations of VLM-based evaluation for individual pairs.
    }
    \label{fig:score_decreases}
\end{figure}

\clearpage
\subsection{Consistency across image pairs}
We provide in \cref{fig:our_histograms} additional joint distributions of TPIPS reference and TPIPS background preservation for our method, as in \cref{fig:metrics}. 
\ourname produces a concentrated distribution, suggesting that our reference similarity and background preservation results are consistent across image pairs.

\begin{figure}[h]
    \centering
    \caption{\textbf{Joint distributions of TPIPS reference and TPIPS background preservation across $\alpha$ and $(T,t)$ settings.}
    \ourname exhibits concentrated distributions, indicating consistency across image pairs.}
    \label{fig:our_histograms}
\end{figure}

\clearpage
\subsection{Controlling FLUX.2 edits with prompts}\label{app:flux_prompts}

Throughout the main paper, we construct a baseline by generating an endpoint with FLUX.2 using a specific prompt (as described in \cref{app:baseline_details}), and then using a morphing method to create a slider (see \cref{app:flux_mrophing}). 
An alternative baseline approach to constructing inspiration sliders is to explicitly specify the desired degree of inspiration in the editing prompt.
Specifically, we use FLUX.2 with the instruction ``Edit the \texttt{subject} in image 1, taking \texttt{level} inspiration from the \texttt{subject} in image 2.''
Here, \texttt{subject} is derived from the dataset as before, while \texttt{level} is specified either numerically as $\{25\%, 50\%, 75\%, 100\%\}$ or verbally as $\{$``low'', ``medium'', ``high'', ``full''$\}$.

We find that varying the requested inspiration level produces largely similar edits, failing to establish a meaningful slider.
This is demonstrated qualitatively in the bottom part of \cref{fig:flux_prompts_comparisons} and quantitatively in \cref{fig:metrics_flux_prompts}, using TPIPS and the two VLM judges (see \cref{app:vlm_judge} for details).
In particular, increasing the requested inspiration level does not consistently increase reference similarity, as measured by these metrics.
Moreover, even the highest requested levels (``full'' and $100\%$) generally achieve much lower reference similarity than the direct subject-replacement prompt used in the main paper, as illustrated in the top part of \cref{fig:flux_prompts_comparisons} and in \cref{fig:metrics_flux_prompts}. 
Therefore, we use the subject-replacement prompt throughout the main paper to construct a stronger morphing-based slider baseline, and report comparisons with these alternatives here.

Importantly, these alternative prompts also exhibit substantial inconsistencies across image pairs, as observed for FLUX.2 in the main paper.
\Cref{fig:metrics_flux_hists} shows the joint distributions of TPIPS reference and TPIPS source background for the different prompting strategies, revealing substantial variation across image pairs, particularly at higher requested inspiration levels.
Furthermore, \cref{tab:flux_prompt_copies} reports the rates of near-copies of the source or reference, using the thresholds defined in \cref{app:copies}.
While stronger inspiration requests generally increase reference near-copies and reduce source near-copies, these trends are not consistently monotonic.
Compared with the subject-replacement prompt, the inspiration-level prompts more frequently leave the source nearly unchanged, whereas subject replacement more frequently produces near-copies of the reference.
Overall, these results demonstrate that directly specifying inspiration levels via text does not provide reliable control over reference-inspired edits.

\begin{figure}[h]
    \centering
    \begin{subfigure}{\linewidth}
        \centering
    \end{subfigure}\\[0.25cm]
    \begin{subfigure}{\linewidth}
        \centering
    \end{subfigure}
    \caption{\textbf{Qualitative comparison of controlling FLUX.2 directly with prompts.}
    In the top of the figure, we compare the subject-replacement prompt used in the main paper (``Main'') with the highest requested inspiration levels (``full'' and $100\%$).
    While ``Main'' can produce interesting edits such as producing a sneaker-like low-heel, the ``full'' or $100\%$ variants barely edit the source image, mainly changing its colors.
    In the bottom of the figure we demonstrate how increasing the requested inspiration level, either verbally or numerically, produces largely similar edits rather than a meaningful progression which enables control over the output.
    }
    \label{fig:flux_prompts_comparisons}
\end{figure}

\begin{figure}[h]
    \centering
    \caption{\textbf{Quantitative comparison of controlling FLUX.2 with prompts.}
    Comparison of \ourname with FLUX.2 under different prompting strategies, evaluated using (a) TPIPS source background versus TPIPS reference, and VLM-based source-layout preservation versus target-appearance similarity using (b) Qwen 3 and (c) Qwen 3.8.
    Varying the requested inspiration level directly through FLUX.2 prompts produces closely clustered results, rather than the distinct, controllable trajectories of \ourname.}
    \label{fig:metrics_flux_prompts}
\end{figure}

\begin{figure}[h]
    \centering
    \caption{\textbf{Consistency of FLUX.2 under different prompts.}
    Joint distributions of TPIPS reference and TPIPS source background for the main-paper subject-replacement prompt and the numerical and textual inspiration-levels prompts.
    All distributions exhibit substantial variation across image pairs, particularly at higher requested inspiration levels, indicating inconsistent edits for a specified and desired inspiration level.
    }
    \label{fig:metrics_flux_hists}
\end{figure}

\begin{table}[h]
\centering
\caption{\textbf{Near-copies outputs under different FLUX.2 prompt variants.}
Percentages of outputs identified as near-copies of the source and reference images, using the thresholds defined in \cref{app:copies}.}
\label{tab:flux_prompt_copies}
\begin{tabular}{lcc}
\toprule
Prompt & Reference near-copies & Source near-copies \\
\midrule
Main & 19.8\% & 1.7\% \\
\midrule
100\%  & 8.1\%  & 8.1\%  \\
75\%   & 7.7\%  & 12.8\% \\
50\%   & 6.8\%  & 12.1\% \\
25\%   & 6.2\%  & 12.1\% \\
\midrule
Full   & 10.0\% & 7.2\%  \\
High   & 8.5\%  & 10.0\% \\
Medium & 8.7\%  & 11.3\% \\
Low    & 7.9\%  & 16.6\% \\
\bottomrule
\end{tabular}
\end{table}

\clearpage
\section{Ablations}\label{app:abaltion}

We investigate the effects of different hyperparameters, design choices, and feature matching strategies.
In each experiment, we vary a single hyperparameter or component while keeping all others fixed, including the random seed.
We evaluate all experiments with TPIPS and the two VLM judges.
Our results demonstrate that the selected configurations generally achieve a favorable balance between source preservation and reference inspiration.
We also demonstrate the importance of the visual reference when using prompt interpolation.

\subsection{Effect of hyperparameters}\label{app:ablate_hyperparams}

We investigate the effects of the threshold $\tau$, which determines which features participate in matching, and the length matching protocol parameter $\rho$, which affects the distribution of copied context tokens when feature lists differ in length.

For the threshold effect, we compare our default $\tau=0.5$ against $\tau\in\{0.4,0.6\}$.
As shown in the top panels of \cref{fig:hyperparam_effect,fig:hyperparam_effect_vlm}, increasing the threshold to $0.6$ reduces reference influence while improving background preservation, as fewer features are transferred.
Conversely, reducing it to $0.4$ increases reference similarity but degrades background preservation, suggesting that less relevant background features are also transferred.
Our default $\tau=0.5$ strikes a balance between these objectives.
We further examine a variant that does not employ thresholding in \cref{app:feature_matching}, demonstrating a tendency to produce morphing-like transformations, since background features of both the source and reference images also participate in the interpolation.

For the length matching protocol parameter $\rho$, we compare our default $\rho=3$ against $\rho\in\{1,2\}$ and ``none''. The ``none'' variant does not duplicate context features. 
As shown in the bottom of \cref{fig:hyperparam_effect,fig:hyperparam_effect_vlm}, lower values generally result in weaker reference influence, with $\rho=1$ and $\rho=2$ producing nearly identical trajectories.
Our default $\rho=3$ enables stronger reference influence while maintaining similar background preservation.

\begin{figure}[h]
    \centering
    \caption{\textbf{Effect of hyperparameters.}
    TPIPS reference versus TPIPS source background for  different thresholds $\tau$ (top) and length matching protocol parameter $\rho$ (bottom).
    Our selected values ($\tau=0.5,\;\rho=3$) strike a balance between reference similarity and background preservation.
    }
    \label{fig:hyperparam_effect}
\end{figure}

\begin{figure}[h]
    \centering
    \caption{\textbf{Effect of hyperparameters (VLM as a judge).}
    Reference versus source layout, measured by VLM (Qwen 3 and Qwen 3.8) for different thresholds $\tau$ (top) and length matching protocol parameter $\rho$ (bottom).
    Our selected values ($\tau=0.5,\;\rho=3$) strike a balance in the tradeoff between reference similarity and background preservation.
    }
    \label{fig:hyperparam_effect_vlm}
\end{figure}

\clearpage
\subsection{Design choices ablation}

We ablate three design choices, using per-layer versus aggregated correspondence masks, interpolating queries in addition to keys and values, and applying feature interpolation in single-stream, double-stream, or both types of attention blocks.

The top rows of \cref{fig:ablate_design,fig:ablate_design_q3,fig:ablate_design_q38} compare our per-layer correspondence maps against maps averaged across layers and used for matching in a subsequent forward pass.
Indeed, averaging can improve background preservation, especially for $(T,t)=(4,4)$, possibly by reducing the effect of inaccuracies in individual layer's relevance maps.
However, aggregating correspondence maps requires an additional forward pass in our implementation when source and reference prompts are identical, as the maps must first be collected across layers before they can be used for feature matching. We therefore adopt per-layer maps for computational efficiency and simplicity.

The middle rows of \cref{fig:ablate_design,fig:ablate_design_q3,fig:ablate_design_q38} evaluate a variant where queries are also interpolated alongside the keys and values.
This degrades background preservation without improving reference similarity, supporting our choice to interpolate only keys and values. 

Finally, the bottom rows of \cref{fig:ablate_design,fig:ablate_design_q3,fig:ablate_design_q38} compare applying feature interpolation exclusively in single-stream or double-stream blocks against using both.
Restricting interpolation to either type of block results in substantially weaker reference influence, while leading to better background preservation.
Interestingly, while single-stream interpolation still achieves meaningful reference influence, double-stream only interpolation has substantially weaker reference influence. 
Thus, using both streams offers a better coverage of the \oursubspace.

\begin{figure}[h]
    \centering
    \caption{\textbf{Design choices ablation.}
    TPIPS reference versus TPIPS source background for different masks (top), interpolated attention features (middle), and used transformer streams (bottom).
    Our design achieves a favorable balance between reference similarity, background preservation, and computational efficiency.
    }
    \label{fig:ablate_design}
\end{figure}

\begin{figure}[h]
    \centering
    \caption{\textbf{Design choices ablation (Qwen 3).}
    Reference versus source layout, measured by Qwen 3 for different masks (top), interpolated attention features (middle), and used transformer streams (bottom).
    Our design achieves a favorable balance between reference similarity, background preservation, and computational efficiency.
    }
    \label{fig:ablate_design_q3}
\end{figure}

\begin{figure}[h]
    \centering
    \caption{\textbf{Design choices ablation (Qwen 3.8).}
    Reference versus source layout, measured by Qwen 3.8 for different masks (top), interpolated attention features (middle), and used transformer streams (bottom).
    Our design achieves a favorable balance between reference similarity, background preservation, and computational efficiency.
    }
    \label{fig:ablate_design_q38}
\end{figure}

\clearpage
\subsection{Text-based feature matching ablation}\label{app:feature_matching}

We evaluate the importance of our text-based feature matching by comparing it against three alternatives: direct spatial interpolation, cosine-similarity matching, and our text-based matching without thresholding and filtering.
In direct spatial interpolation, source and reference features are interpolated at the same spatial locations.
In cosine-similarity matching, we first compute the cosine similarity between each source feature to all reference features. Then, each source feature is paired with its most similar reference feature, allowing multiple source features to match the same reference feature.
Finally, matching without thresholding retains our text-based relevance ranking but interpolates all features, including those with low relevance to the subject.

Quantitative evaluations appear in \cref{fig:feature_matching_ablation} and qualitative comparisons in \cref{fig:feature_matching_sliders}.
All three alternatives exhibit morphing-like behavior, especially with $(T,t)=(4,4)$, increasingly transforming the entire image as inspiration strength increases.
While this can achieve larger reference similarity, especially for $(4,4)$, it substantially and disproportionately alters the source layout and background.
In contrast, our text-based matching with threshold preserves these aspects while incorporating reference characteristics, demonstrating the importance of restricting feature interpolation to subject-relevant regions.

\begin{figure}[h]
    \centering
    \caption{\textbf{Qualitative comparisons of text-based matching ablation.}
    Comparison of \ourname against alternative strategies to our text-based matching: Direct spatial feature matching (``Direct''), Cosine similarity matching (``Cosine Sim.''), and our text-based matching without relevance filtering (``No threshold'').
    The alternative strategies produce morphing-like results, retaining almost no aspects of the source image when $\alpha=1$.
    In contrast, our text-based matching with thresholded filtering preserves the source layout and background even at high inspiration levels, producing an edit of the image rather than replacing it completely.
    Inspiration magnitude increases from left to right, with $\alpha\in\{0.25,0.5,0.75,1\}$.
    }
    \label{fig:feature_matching_sliders}
\end{figure}

\begin{figure}[h]
    \centering
    \caption{\textbf{Quantitative evaluation of text-based matching ablation.}
    Comparison of \ourname against alternative strategies to our text-based matching: Direct spatial feature matching (``Direct''), Cosine similarity matching (``Cosine Sim.''), and our text-based matching without relevance filtering (``No threshold'').
    The top row compares TPIPS reference versus TPIPS source background, and the middle and bottom rows compare VLM-based source layout preservation versus target-appearance similarity evaluated by Qwen 3 and Qwen 3.8, respectively.
    Unlike the proposed alternatives, \ourname maintains source layout and background preservation across different levels of reference influence.
    }
    \label{fig:feature_matching_ablation}
\end{figure}

\clearpage
\subsection{Influence of the visual reference}

Our dataset includes 470 source-reference pairs, $66.8\%$ of them use the same prompts for both source and reference images, while $33.2\%$ use different prompts combined through prompt interpolation (\cref{app:continuous}).
For the latter, we further validate whether the visual reference contributes to the edit beyond the textual conditioning.
Specifically, we show in \cref{fig:prompt_reference} examples with identical prompt interpolation but different visual references.
Indeed, different reference images sharing the same text prompt produce distinct edits of the same source image, clearly incorporating aspects specific to each reference subject.
For example, the left examples insert the reference armchair into the source scene, while the right example add either the distinct onion dome of the Taj Mahal or the Great Gate's red arch and small domed pavilions into the Mayan pyramid. In both examples, the random seed is fixed.
This demonstrates that our generated edits depend on the visual reference and are not dictated solely by textual conditioning.

\begin{figure}[h]
    \centering
    \caption{\textbf{Influence of the visual reference.}
    Different reference images sharing the same text prompt (``an armchair'' or ``a building'') produce distinct edits of the same source image under identical prompt interpolation and editing settings ($\alpha=1$ in both images, $(T,t)=(4,4)$ or $(6,5)$ for the left and right, respectively).
    }
    \label{fig:prompt_reference}
\end{figure}

\clearpage
\section{Parameters used for Fig.~\ref{fig:teaser}}

Each grid in \cref{fig:teaser} shows different levels of source structure preservation, with the top, middle, and bottom rows corresponding to $(T,t)=(4,3),(6,5),(4,4)$, respectively. 
Each column represents an inspiration magnitude $\alpha\in(0,1]$.
The selected $\alpha$ values for each grid are reported in \cref{tab:teaser_params}.

\begin{table}[h]
\centering
\caption{Parameters used for each category in \cref{fig:teaser}.}
\label{tab:teaser_params}
\begin{tabular}{lcccc}
\toprule
Grid & $\alpha_1$ & $\alpha_2$ & $\alpha_3$ & $\alpha_4$ \\
\midrule
Bag $\rightarrow$ Bag & 0.75 & 0.875 & 0.9375 & 1 \\
Building $\rightarrow$ Pyramid & 0.375 & 0.625 & 0.875 & 1 \\
Cookie $\rightarrow$ Cupcake & 0.5 & 0.75 & 0.875 & 1 \\
Lion $\rightarrow$ Deer & 0.44 & 0.6 & 0.75 & 1 \\ 
\bottomrule
\end{tabular}
\end{table}

%% file: tables/slider_metrics.tex
\begin{table}[h]
    \centering
    \caption{\textbf{Quantitative comparisons of \ourname to alternative morphing-based sliders.} 
    \metricbest{Best} and \metricsecond{second-best} results within each group of three methods are highlighted. NIQE scores are computed over seven intermediate images excluding the endpoints and averaging. Note this is unlike the NIQE computed in \cref{fig:metrics_inspiration}, where NIQE was computed separately for each inspiration magnitude.}
    \label{tab:slider_metrics}
    \setlength{\tabcolsep}{3pt}
    \begin{tabular}{lccccccccc}
    \toprule
    \textbf{Method}
    & \shortstack{PPL\\TPIPS$\downarrow$}
    & \shortstack{PDV\\TPIPS$\downarrow$}
    & \shortstack{PPL\\LPIPS$\downarrow$}
    & \shortstack{PDV\\LPIPS$\downarrow$}
    & \shortstack{Sampled\\KD-DINO\\64px$\downarrow$}
    & \shortstack{Sampled\\KD-DINO\\128px$\downarrow$}
    & \shortstack{Midpoint\\KD-DINO\\64px$\downarrow$}
    & \shortstack{Midpoint\\KD-DINO\\128px$\downarrow$}
    & \shortstack{NIQE$\downarrow$} \\
    \midrule
    Ours (4,3) & \metricbest{4.13} & \metricsecond{8.34} & \metricbest{5.31} & \metricsecond{9.11} & \metricbest{0.06} & \metricbest{0.052} & \metricbest{0.06} & \metricbest{0.066} & \metricbest{3.91} \\
    Ours (4,3) + DiffMorpher & \metricsecond{4.41} & \metricbest{6.39} & \metricsecond{5.76} & \metricbest{6.34} & \metricsecond{0.10} & \metricsecond{0.061} & \metricsecond{0.14} & \metricsecond{0.105} & \metricsecond{4.58} \\
    Ours (4,3) + FlowMorph & 5.25 & 10.92 & 7.49 & 16.59 & 0.17 & 0.129 & 0.23 & 0.171 & 5.35 \\
    \midrule
    Ours (6,5) & \metricbest{5.27} & \metricsecond{14.44} & \metricbest{6.87} & \metricsecond{16.61} & \metricbest{0.09} & \metricbest{0.068} & \metricbest{0.09} & \metricbest{0.086} & \metricbest{3.74} \\
    Ours (6,5) + DiffMorpher & \metricsecond{5.37} & \metricbest{11.95} & \metricsecond{7.14} & \metricbest{9.66} & \metricsecond{0.12} & \metricsecond{0.076} & \metricsecond{0.16} & \metricsecond{0.129} & \metricsecond{4.48} \\
    Ours (6,5) + FlowMorph & 6.18 & 15.81 & 8.83 & 22.96 & 0.19 & 0.143 & 0.27 & 0.204 & 5.30 \\
    \midrule
    Ours (4,4) & \metricsecond{6.89} & \metricbest{17.73} & \metricsecond{9.47} & \metricsecond{23.43} & \metricbest{0.07} & \metricbest{0.075} & \metricbest{0.08} & \metricbest{0.108} & \metricbest{3.79} \\
    Ours (4,4) + DiffMorpher & \metricbest{6.82} & \metricsecond{24.30} & \metricbest{9.00} & \metricbest{12.41} & \metricsecond{0.13} & \metricsecond{0.096} & \metricsecond{0.20} & \metricsecond{0.193} & \metricsecond{4.69} \\
    Ours (4,4) + FlowMorph & 7.41 & 29.00 & 9.82 & 30.52 & 0.20 & 0.154 & 0.31 & 0.258 & 5.32 \\
    \bottomrule
    \end{tabular}
\end{table}

\begin{table}[h]
    \centering
    \caption{\textbf{KD-DINO comparisons for middle frames in slider sequences.} \metricbest{Best} and \metricsecond{second-best} results within each group of three methods are highlighted.}
    \label{tab:slider_metrics_kddino}
    \begin{tabular}{lcccccc}
    \toprule
    Method & \shortstack{Left\\64px$\downarrow$} & \shortstack{Midpoint\\64px$\downarrow$} & \shortstack{Right\\64px$\downarrow$} & \shortstack{Left\\128px$\downarrow$} & \shortstack{Midpoint\\128px$\downarrow$} & \shortstack{Right\\128px$\downarrow$} \\ 
    \midrule
    Ours (4,3) & \metricbest{0.06} & \metricbest{0.06} & \metricbest{0.07} & \metricbest{0.052} & \metricbest{0.066} & \metricbest{0.078} \\
    Ours (4,3) + DiffMorpher & \metricsecond{0.12} & \metricsecond{0.14} & \metricsecond{0.13} & \metricsecond{0.081} & \metricsecond{0.105} & \metricsecond{0.099} \\
    Ours (4,3) + FlowMorph & 0.22 & 0.23 & 0.20 & 0.149 & 0.171 & 0.164 \\
    \midrule
    Ours (6,5) & \metricbest{0.09} & \metricbest{0.09} & \metricbest{0.10} & \metricbest{0.070} & \metricbest{0.086} & \metricbest{0.098} \\
    Ours (6,5) + DiffMorpher & \metricsecond{0.14} & \metricsecond{0.16} & \metricsecond{0.16} & \metricsecond{0.103} & \metricsecond{0.129} & \metricsecond{0.125} \\
    Ours (6,5) + FlowMorph & 0.24 & 0.27 & 0.23 & 0.166 & 0.204 & 0.191 \\
    \midrule
    Ours (4,4) & \metricbest{0.07} & \metricbest{0.08} & \metricbest{0.09} & \metricbest{0.084} & \metricbest{0.108} & \metricbest{0.118} \\
    Ours (4,4) + DiffMorpher & \metricsecond{0.17} & \metricsecond{0.20} & \metricsecond{0.18} & \metricsecond{0.146} & \metricsecond{0.193} & \metricsecond{0.164} \\
    Ours (4,4) + FlowMorph & 0.27 & 0.31 & 0.26 & 0.195 & 0.258 & 0.216 \\
    \bottomrule
    \end{tabular}
\end{table}

%% file: sec/X3_app_limitations.tex
\section{\ourname limitations}\label{app:limits}

We elaborate here on the main limitations of \ourname as discussed in \cref{sec:conclusions}, regarding its applicability to global transformations, the structural alignment of matched features, and the measurement of inspiration cutoff scale. We also discuss \ourname sensitivity to text prompts and the visual uniformity of sliders.

\subsection{Global transformations}

Our approach relies on text-based feature matching to identify subject aspects in the reference images and transfer them to the subject in the source images.
Thus, it is primarily suited for subject-level edits, rather than global transformations such as style transfer.
However, as shown in \cref{app:ablate_hyperparams,app:feature_matching}, using lower thresholds or even removing thresholds completely expands our applicability and allows more global transformations such as image morphing.

\subsection{Structural correspondences between source and
reference}

Matching features according to their relevance to a textual concept does not necessarily establish structural correspondence between the source and reference subjects.
Features with similar semantic relevance may belong to different spatial or anatomical regions, potentially leading to misplaced or duplicated structures.
As illustrated in \cref{fig:correspondences}, features from the reference tiger's face are matched to multiple regions of the source horse, primarily its head and tail, and partly to its right hind leg.
This results in an unnatural edit with two heads, one at the original location of the horse's head and another at its tail.

\begin{figure}[h]
    \centering
    \caption{\textbf{Limitation of text-based feature matching.}
    Semantic matching does not guarantee structural correspondence. Features from the reference tiger's face are matched to multiple regions of the source horse, producing an unnatural two-headed result ($T=4,t=3,\alpha=1$). Matches are marked by the colorful lines.
    }
    \label{fig:correspondences}
\end{figure}

\subsection{Limitations of direct scale evaluation}

Our method uses the starting timestep of the flow sampling process as a proxy for controlling the inspiration cutoff scale, and our evaluation metrics also only indirectly assess the inspiration cutoff scale.
Indeed, directly measuring this scale is challenging, as the source and edited images may differ in subject alignment, color, texture, and geometry, making it difficult to quantify at which scale the edit occurred.

Frequency-based comparisons, such as Fourier Ring Correlation~\cite{koho2019fourier} and Laplacian-pyramid based metrics~\cite{laparra2016perceptual}, offer ways to compare images across spatial frequency bands.
However, such comparisons are sensitive to differences unrelated to the intended structural transformations, including misalignment and appearance changes of the subject.
Consequently, frequency differences do not necessarily reflect the scales at which inspiration modifies the source image.

Moreover, as discussed in \cref{sec:intro}, despite the widespread use of ``structure'' and  ``appearance'', there is no universally accepted cutoff scale separating the two, as it depends on the image content and its resolution.
Even within specific editing tasks, such as appearance transfer, spatial frequencies do not uniquely distinguish structure from appearance.
For instance, appearance transfer methods such as CIA~\citep{alaluf2024cross} can substantially alter an object's color while preserving its geometry.
Yet, broad color variations often affect low spatial frequencies~\citep{yang2020fda, lai2026toward}, making it difficult to distinguish their appearance changes from coarse-scale structural modifications. 

Given these limitations, we rely on proxy metrics such as TPIPS, LPIPS, CLIP, DINO, and VLM-based evaluations to indirectly assess the effects of the inspiration cutoff scale, rather than measuring it directly.
Our control leverages the approximate coarse-to-fine behavior associated with diffusion and flow timesteps~\citep{choi2022perception, rissanen2023generative}.
Developing a direct measure of the scale of an edit remains an interesting direction for future work.

\subsection{FLUX.2 sensitivity to the prompt}

Our method relies on FLUX.2 to generate images conditioned on the source or reference image and its corresponding text prompt.
We observe that even when the prompt correctly describes an image, overly general descriptions, such as ``a building'' for a pyramid or ``a cat'' for a lion, may cause FLUX.2 to modify the image rather than preserve it (\cref{fig:sensitivity}).
Naturally, these unintended modifications can propagate through the edit sequence, resulting in an undesirable slider. 
This sensitivity can be mitigated through more specific prompts, such as ``a pyramid'' and ``a lion''.

\begin{figure}[h]
    \centering
    \caption{\textbf{FLUX.2 sensitivity to text prompts.}
    Even when a prompt correctly describes an image, overly general descriptions can cause FLUX.2 to modify the input image rather than preserve it, introducing an unintended edit.
    }
    \label{fig:sensitivity}
\end{figure}

\subsection{Visual uniformity of sliders}

Although $\alpha$ provides continuous control over inspiration magnitude, equal changes in $\alpha$ do not necessarily produce equally noticeable visual changes.
Consequently, our linearly spaced sliders can exhibit abrupt transitions, particularly when lower inspiration magnitudes yield similar results.
We therefore explore quadratic spacing,
$\alpha=1-\big(1-\frac{i}{8}\big)^2$, $i=1,\ldots,8$,
which allocates more samples to higher inspiration magnitudes.
As shown in \cref{fig:quadratic}, this alternative spacing can produce smoother visual transitions.
Nevertheless, the relationship between $\alpha$ and perceptual change can vary across image pairs, so no fixed spacing guarantees uniformly smooth transitions.

\begin{figure}[h]
    \centering
    \caption{\textbf{Linear versus quadratic spacing.}
    Comparison of linear and quadratic sampling of $\alpha$ for the same source-reference pairs and edited endpoints.
    Quadratic spacing allocates more samples to higher inspiration magnitudes, producing smoother transitions in these examples.
    The corresponding $\alpha$ values are shown above each image.
    }
    \label{fig:quadratic}
\end{figure}

%% file: main.bib
@String(CVPR= {IEEE Conf. Comput. Vis. Pattern Recog.})

@String(ICCV= {Int. Conf. Comput. Vis.})

@String(BMVC= {Brit. Mach. Vis. Conf.})

@String(TOG= {ACM Trans. Graph.})

@String(ICASSP=	{ICASSP})

@String(CVPR  = {CVPR})

@String(ICCV  = {ICCV})

@String(BMVC  =	{BMVC})

@String(TOG   = {ACM TOG})

@inproceedings{shin2025exploring,
  title={Exploring multimodal diffusion transformers for enhanced prompt-based image editing},
  author={Shin, Joonghyuk and Hwang, Alchan and Kim, Yujin and Kim, Daneul and Park, Jaesik},
  booktitle={2025 IEEE/CVF International Conference on Computer Vision (ICCV)},
  pages={19492--19502},
  year={2025},
  organization={IEEE}
}

@inproceedings{ge2026vision,
  title={Vision-Language Binding in In-Context Image Generation},
  author={Ge, Chris and Gandikota, Rohit and Torralba, Antonio and Shaham, Tamar Rott},
  booktitle={Mechanistic Interpretability Workshop at ICML 2026},
  year={2026}
}

@InProceedings{pmlr-v267-lu25v,
  title = 	 {{T}o{MA}: Token Merge with Attention for Diffusion Models},
  author =       {Lu, Wenbo and Zheng, Shaoyi and Xia, Yuxuan and Wang, Shengjie},
  booktitle = 	 {Proceedings of the 42nd International Conference on Machine Learning},
  pages = 	 {40930--40951},
  year = 	 {2025},
  editor = 	 {Singh, Aarti and Fazel, Maryam and Hsu, Daniel and Lacoste-Julien, Simon and Berkenkamp, Felix and Maharaj, Tegan and Wagstaff, Kiri and Zhu, Jerry},
  volume = 	 {267},
  series = 	 {Proceedings of Machine Learning Research},
  month = 	 {13--19 Jul},
  publisher =    {PMLR},
}

@inproceedings{manor2026spanning,
  title={Spanning the visual analogy space with a weight basis of {LoRAs}},
  author={Manor, Hila and Gal, Rinon and Maron, Haggai and Michaeli, Tomer and Chechik, Gal},
  booktitle={European Conference on Computer Vision},
  pages={323--341},
  year={2026},
  organization={Springer}
}

@inproceedings{go2026eye,
  title={Eye-for-an-eye: Appearance Transfer with Dense Semantic Correspondence in Diffusion Models},
  author={Go, Sooyeon and Choi, Kyungmook and Shin, Minjung and Uh, Youngjung},
  booktitle={2026 IEEE/CVF Winter Conference on Applications of Computer Vision (WACV)},
  pages={4641--4650},
  year={2026},
  organization={IEEE}
}

@inproceedings{alaluf2024cross,
  title={Cross-image attention for zero-shot appearance transfer},
  author={Alaluf, Yuval and Garibi, Daniel and Patashnik, Or and Averbuch-Elor, Hadar and Cohen-Or, Daniel},
  booktitle={ACM SIGGRAPH 2024 conference papers},
  pages={1--12},
  year={2024}
}

@article{gong2025fcat,
  title={{FCAT}-Diff: Flexible and consistent appearance transfer based on training-free diffusion model},
  author={Gong, Zhengyi and Shao, Mingwen and Liu, Chang and Lv, Xiang and Liu, Huan},
  journal={Computers \& Graphics},
  volume={130},
  pages={104247},
  year={2025},
  publisher={Elsevier}
}

@inproceedings{gu2026training,
  title={A training-free framework for high-fidelity appearance transfer via diffusion transformers},
  author={Gu, Shengrong and Wang, Ye and Wu, Song and Ma, Rui and Wang, Qian and Wang, Lanjun and Yi, Zili},
  booktitle={ICASSP 2026-2026 IEEE International Conference on Acoustics, Speech and Signal Processing (ICASSP)},
  pages={10322--10326},
  year={2026},
  organization={IEEE}
}

@article{park2020swapping,
  title={Swapping autoencoder for deep image manipulation},
  author={Park, Taesung and Zhu, Jun-Yan and Wang, Oliver and Lu, Jingwan and Shechtman, Eli and Efros, Alexei and Zhang, Richard},
  journal={Advances in neural information processing systems},
  volume={33},
  pages={7198--7211},
  year={2020}
}

@inproceedings{tumanyan2022splicing,
  title={Splicing {ViT} features for semantic appearance transfer},
  author={Tumanyan, Narek and Bar-Tal, Omer and Bagon, Shai and Dekel, Tali},
  booktitle={2022 IEEE/CVF Conference on Computer Vision and Pattern Recognition (CVPR)},
  pages={10738--10747},
  year={2022},
  organization={IEEE}
}

@article{li2025reversible,
  title={Reversible Inversion for Training-Free Exemplar-guided Image Editing},
  author={Li, Yuke and Gao, Lianli and Zhang, Ji and Zeng, Pengpeng and Xiang, Lichuan and Wen, Hongkai and Shen, Heng Tao and Song, Jingkuan},
  journal={arXiv preprint arXiv:2512.01382},
  year={2025}
}

@article{he2025freeedit,
  title={Freeedit: Mask-free reference-based image editing with multi-modal instruction},
  author={He, Runze and Ma, Kai and Huang, Linjiang and Huang, Shaofei and Gao, Jialin and Wei, Xiaoming and Dai, Jiao and Han, Jizhong and Liu, Si},
  journal={IEEE Transactions on Pattern Analysis and Machine Intelligence},
  year={2025},
  publisher={IEEE}
}

@inproceedings{yang2023paint,
  title={Paint by example: Exemplar-based image editing with diffusion models},
  author={Yang, Binxin and Gu, Shuyang and Zhang, Bo and Zhang, Ting and Chen, Xuejin and Sun, Xiaoyan and Chen, Dong and Wen, Fang},
  booktitle={2023 IEEE/CVF Conference on Computer Vision and Pattern Recognition (CVPR)},
  pages={18381--18391},
  year={2023},
  organization={IEEE}
}

@misc{bfl2025representation,
  author    = {{Black Forest Labs}},
  title     = {{FLUX.2}: Analyzing and Enhancing the Latent Space of {FLUX} -- Representation Comparison},
  year      = {2025},
  url       = {https://bfl.ai/research/representation-comparison},
}

@article{labs2025flux,
  title={{FLUX}.1 kontext: Flow matching for in-context image generation and editing in latent space},
  author={Labs, Black Forest and Batifol, Stephen and Blattmann, Andreas and Boesel, Frederic and Consul, Saksham and Diagne, Cyril and Dockhorn, Tim and English, Jack and English, Zion and Esser, Patrick and others},
  journal={arXiv preprint arXiv:2506.15742},
  year={2025}
}

@inproceedings{wu2026omnigen2,
  title={{OmniGen}2: Towards instruction-aligned multimodal generation},
  author={Wu, Chenyuan and Wang, Jiahao and Zheng, Pengfei and Yan, Ruiran and Xiao, Shitao and Luo, Xin and Wang, Yueze and Li, Wanli and Jiang, Xiyan and Liu, Yexin and others},
  booktitle={Proceedings of the IEEE/CVF Conference on Computer Vision and Pattern Recognition},
  pages={21964--21975},
  year={2026}
}

@inproceedings{ImageAnalogies,
author = {Hertzmann, Aaron and Jacobs, Charles E. and Oliver, Nuria and Curless, Brian and Salesin, David H.},
title = {Image analogies},
year = {2001},
isbn = {158113374X},
publisher = {Association for Computing Machinery},
address = {New York, NY, USA},
doi = {10.1145/383259.383295},
booktitle = {Proceedings of the 28th Annual Conference on Computer Graphics and Interactive Techniques},
pages = {327–340},
numpages = {14},
series = {SIGGRAPH '01}
}

@article{gong2026relationadapter,
  title={Relationadapter: Learning and transferring visual relation with diffusion transformers},
  author={Gong, Yan and Song, Yiren and Li, Yicheng and Li, Chenglin and Zhang, Yin},
  journal={Advances in Neural Information Processing Systems},
  volume={38},
  pages={97367--97393},
  year={2026}
}

@inproceedings{wolf2026continuous,
  title={Continuous Control of Editing Models via Adaptive-Origin Guidance},
  author={Wolf, Alon and Katzir, Chen and Aberman, Kfir and Patashnik, Or},
  booktitle={Proceedings of the Special Interest Group on Computer Graphics and Interactive Techniques Conference Conference Papers},
  pages={1--12},
  year={2026}
}

@inproceedings{parihar2026kontinuous,
  title={Kontinuous kontext: Continuous strength control for instruction-based image editing},
  author={Parihar, Rishubh and Patashnik, Or and Ostashev, Daniil and Radhakrishnan, Venkatesh Babu and Cohen-Or, Daniel and Wang, Kuan-Chieh Jackson},
  booktitle={Proceedings of the IEEE/CVF Conference on Computer Vision and Pattern Recognition},
  pages={37929--37939},
  year={2026}
}

@inproceedings{chen2024anydoor,
  title={Anydoor: Zero-shot object-level image customization},
  author={Chen, Xi and Huang, Lianghua and Liu, Yu and Shen, Yujun and Zhao, Deli and Zhao, Hengshuang},
  booktitle={2024 IEEE/CVF Conference on Computer Vision and Pattern Recognition (CVPR)},
  pages={6593--6602},
  year={2024},
  organization={IEEE}
}

@inproceedings{chen2025unireal,
  title={Unireal: Universal image generation and editing via learning real-world dynamics},
  author={Chen, Xi and Zhang, Zhifei and Zhang, He and Zhou, Yuqian and Kim, Soo Ye and Liu, Qing and Li, Yijun and Zhang, Jianming and Zhao, Nanxuan and Wang, Yilin and others},
  booktitle={2025 IEEE/CVF Conference on Computer Vision and Pattern Recognition (CVPR)},
  pages={12501--12511},
  year={2025},
  organization={IEEE}
}

@article{lu2026pairedit,
  title={Pairedit: Learning semantic variations for exemplar-based image editing},
  author={Lu, Haoguang and Chen, Jiacheng and Yang, Zhenguo and Gnanha, Aurele and Wang, Fu Lee and Li, Qing and Mao, Xudong},
  journal={Advances in Neural Information Processing Systems},
  volume={38},
  pages={31867--31894},
  year={2026}
}

@article{yang2023imagebrush,
  title={Imagebrush: Learning visual in-context instructions for exemplar-based image manipulation},
  author={Yang, Yifan and Peng, Houwen and Shen, Yifei and Yang, Yuqing and Hu, Han and Qiu, Lili and Koike, Hideki and others},
  journal={Advances in Neural Information Processing Systems},
  volume={36},
  pages={48723--48743},
  year={2023}
}

@article{Liao2017Visual,
author = {Liao, Jing and Yao, Yuan and Yuan, Lu and Hua, Gang and Kang, Sing Bing},
title = {Visual attribute transfer through deep image analogy},
year = {2017},
issue_date = {August 2017},
publisher = {Association for Computing Machinery},
address = {New York, NY, USA},
volume = {36},
number = {4},
issn = {0730-0301},
doi = {10.1145/3072959.3073683},
journal = {ACM Trans. Graph.},
month = jul,
articleno = {120},
numpages = {15},
}

@inproceedings{Kim_2025_BMVC,
author    = {Namu Kim and Wonbin Kweon and Minsoo Kim and Hwanjo Yu},
title     = {Q-Align: Alleviating Attention Leakage in Zero-Shot Appearance Transfer via Query-Query Alignment},
booktitle = {36th British Machine Vision Conference 2025, {BMVC} 2025, Sheffield, UK, November 24-27, 2025},
publisher = {BMVA},
year      = {2025},
url       = {https://bmva-archive.org.uk/bmvc/2025/assets/papers/Paper_700/paper.pdf}
}

@inproceedings{tang2023daam,
  title={What the {DAAM}: Interpreting stable diffusion using cross attention},
  author={Tang, Raphael and Liu, Linqing and Pandey, Akshat and Jiang, Zhiying and Yang, Gefei and Kumar, Karun and Stenetorp, Pontus and Lin, Jimmy and T{\"u}re, Ferhan},
  booktitle={Proceedings of the 61st Annual Meeting of the Association for Computational Linguistics (Volume 1: Long Papers)},
  pages={5644--5659},
  year={2023}
}

@InProceedings{pmlr-v139-radford21a,
  title = 	 {Learning Transferable Visual Models From Natural Language Supervision},
  author =       {Radford, Alec and Kim, Jong Wook and Hallacy, Chris and Ramesh, Aditya and Goh, Gabriel and Agarwal, Sandhini and Sastry, Girish and Askell, Amanda and Mishkin, Pamela and Clark, Jack and Krueger, Gretchen and Sutskever, Ilya},
  booktitle = 	 {Proceedings of the 38th International Conference on Machine Learning},
  pages = 	 {8748--8763},
  year = 	 {2021},
  editor = 	 {Meila, Marina and Zhang, Tong},
  volume = 	 {139},
  series = 	 {Proceedings of Machine Learning Research},
  month = 	 {18--24 Jul},
  publisher =    {PMLR},
  url = 	 {https://proceedings.mlr.press/v139/radford21a.html},
}

@article{wang2004image,
  title={Image quality assessment: from error visibility to structural similarity},
  author={Wang, Zhou},
  journal={IEEE transactions on image processing},
  volume={13},
  number={4},
  pages={600--612},
  year={2004},
  publisher={IEEE}
}

@inproceedings{choi2022perception,
  title={Perception prioritized training of diffusion models},
  author={Choi, Jooyoung and Lee, Jungbeom and Shin, Chaehun and Kim, Sungwon and Kim, Hyunwoo and Yoon, Sungroh},
  booktitle={2022 IEEE/CVF Conference on Computer Vision and Pattern Recognition (CVPR)},
  pages={11462--11471},
  year={2022},
  organization={IEEE}
}

@article{goldschmidt1991dialectics,
  title={The dialectics of sketching},
  author={Goldschmidt, Gabriela},
  journal={Creativity research journal},
  volume={4},
  number={2},
  pages={123--143},
  year={1991},
  publisher={Taylor \& Francis}
}

@article{gonccalves2014inspires,
  title={What inspires designers? Preferences on inspirational approaches during idea generation},
  author={Gon{\c{c}}alves, Milene and Cardoso, Carlos and Badke-Schaub, Petra},
  journal={Design studies},
  volume={35},
  number={1},
  pages={29--53},
  year={2014},
  publisher={Elsevier}
}

@article{dorst2001creativity,
  title={Creativity in the design process: co-evolution of problem--solution},
  author={Dorst, Kees and Cross, Nigel},
  journal={Design studies},
  volume={22},
  number={5},
  pages={425--437},
  year={2001},
  publisher={Elsevier}
}

@article{eckert2000sources,
  title={Sources of inspiration: a language of design},
  author={Eckert, Claudia and Stacey, Martin},
  journal={Design studies},
  volume={21},
  number={5},
  pages={523--538},
  year={2000},
  publisher={Elsevier}
}

@inproceedings{sharma2024alchemist,
  title={Alchemist: Parametric control of material properties with diffusion models},
  author={Sharma, Prafull and Jampani, Varun and Li, Yuanzhen and Jia, Xuhui and Lagun, Dmitry and Durand, Fredo and Freeman, Bill and Matthews, Mark},
  booktitle={2024 IEEE/CVF Conference on Computer Vision and Pattern Recognition (CVPR)},
  pages={24130--24141},
  year={2024},
  organization={IEEE}
}

@inproceedings{magar2025lightlab,
  title={Lightlab: Controlling light sources in images with diffusion models},
  author={Magar, Nadav and Hertz, Amir and Tabellion, Eric and Pritch, Yael and Rav-Acha, Alex and Shamir, Ariel and Hoshen, Yedid},
  booktitle={Proceedings of the Special Interest Group on Computer Graphics and Interactive Techniques Conference Conference Papers},
  pages={1--11},
  year={2025}
}

@inproceedings{parihar2024precisecontrol,
  title={Precisecontrol: Enhancing text-to-image diffusion models with fine-grained attribute control},
  author={Parihar, Rishubh and Sachidanand, VS and Mani, Sabariswaran and Karmali, Tejan and Venkatesh Babu, R},
  booktitle={European Conference on Computer Vision},
  pages={469--487},
  year={2024},
  organization={Springer}
}

@inproceedings{gandikota2024concept,
  title={Concept sliders: Lora adaptors for precise control in diffusion models},
  author={Gandikota, Rohit and Materzy{\'n}ska, Joanna and Zhou, Tingrui and Torralba, Antonio and Bau, David},
  booktitle={European Conference on Computer Vision},
  pages={172--188},
  year={2024},
  organization={Springer}
}

@article{ke2023segment,
  title={Segment anything in high quality},
  author={Ke, Lei and Ye, Mingqiao and Danelljan, Martin and Tai, Yu-Wing and Tang, Chi-Keung and Yu, Fisher and others},
  journal={Advances in Neural Information Processing Systems},
  volume={36},
  pages={29914--29934},
  year={2023}
}

@inproceedings{liu2024grounding,
  title={Grounding {DINO}: Marrying {DINO} with grounded pre-training for open-set object detection},
  author={Liu, Shilong and Zeng, Zhaoyang and Ren, Tianhe and Li, Feng and Zhang, Hao and Yang, Jie and Jiang, Qing and Li, Chunyuan and Yang, Jianwei and Su, Hang and others},
  booktitle={European conference on computer vision},
  pages={38--55},
  year={2024},
  organization={Springer}
}

@inproceedings{zheng2026flowmorph,
  title={FlowMorph: Revealing an Optimizable Flow Latent Space for Controlled Image Morphing},
  author={Zheng, Yan and Yang, Yi and Guo, Lanqing and Wang, Zhangyang},
  booktitle={2026 IEEE/CVF Winter Conference on Applications of Computer Vision (WACV)},
  pages={2455--2464},
  year={2026},
  organization={IEEE}
}

@inproceedings{cao2025freemorph,
  title={Freemorph: Tuning-free generalized image morphing with diffusion model},
  author={Cao, Yukang and Si, Chenyang and Wang, Jinghao and Liu, Ziwei},
  booktitle={2025 IEEE/CVF International Conference on Computer Vision (ICCV)},
  pages={18111--18120},
  year={2025},
  organization={IEEE}
}

@inproceedings{zhang2024diffmorpher,
  title={Diffmorpher: Unleashing the capability of diffusion models for image morphing},
  author={Zhang, Kaiwen and Zhou, Yifan and Xu, Xudong and Dai, Bo and Pan, Xingang},
  booktitle={2024 IEEE/CVF Conference on Computer Vision and Pattern Recognition (CVPR)},
  pages={7912--7921},
  year={2024},
  organization={IEEE}
}

@inproceedings{
huberman2026token,
title={Token-to-Token Alignment of Text Embeddings for Semantic Blending},
author={Saar Huberman and Ron Mokady and Or Patashnik and Daniel Cohen-Or},
booktitle={The Fortieth Annual Conference on Neural Information Processing Systems},
year={2026},
url={https://openreview.net/forum?id=XBnPswY31B}
}

@inproceedings{
ekin2026unreasonable,
title={The Unreasonable Effectiveness of Text Embedding Interpolation for Continuous Image Steering},
author={Yi{\u{g}}it Ekin and Yossi Gandelsman},
booktitle={The Fortieth Annual Conference on Neural Information Processing Systems},
year={2026},
url={https://openreview.net/forum?id=654S7hINSk}
}

@article{wolberg1998image,
  title={Image morphing: a survey},
  author={Wolberg, George},
  journal={The visual computer},
  volume={14},
  number={8-9},
  pages={360--372},
  year={1998},
  publisher={Springer Nature BV}
}

@misc{pexels,
  author       = {{Pexels}},
  title        = {Pexels: Free Stock Photos, Royalt Free Images \& Copyright Free Pictures},
  howpublished = {\url{https://www.pexels.com/}},
  year         = {2026},
  note         = {Accessed: 2026-10-27}
}

@misc{unsplash,
  author       = {{Unsplash}},
  title        = {Unsplash: Beautiful Free Images \& Pictures},
  howpublished = {\url{https://unsplash.com/}},
  year         = {2026},
  note         = {Accessed: 2026-10-27}
}

@inproceedings{Rombach22LDM,
  title={High-resolution image synthesis with latent diffusion models},
  author={Rombach, Robin and Blattmann, Andreas and Lorenz, Dominik and Esser, Patrick and Ommer, Bj{\"o}rn},
  booktitle={Proceedings of the {IEEE} Conference on Computer Vision and Pattern Recognition (CVPR)},
  pages={10684--10695},
  year={2022}
}

@InProceedings{manor24zero,
  title = 	 {Zero-Shot Unsupervised and Text-Based Audio Editing Using {DDPM} Inversion},
  author =       {Manor, Hila and Michaeli, Tomer},
  booktitle = 	 {Proceedings of the 41st International Conference on Machine Learning},
  pages = 	 {34603--34629},
  year = 	 {2024},
  volume = 	 {235},
  series = 	 {Proceedings of Machine Learning Research},
  month = 	 {21--27 Jul},
  publisher =    {PMLR},
}

@inproceedings{haas2024discovering,
  title={Discovering interpretable directions in the semantic latent space of diffusion models},
  author={Haas, Ren{\'e} and Huberman-Spiegelglas, Inbar and Mulayoff, Rotem and Gra{\ss}hof, Stella and Brandt, Sami S and Michaeli, Tomer},
  booktitle={2024 ieee 18th international conference on automatic face and gesture recognition (fg)},
  pages={1--9},
  year={2024},
  organization={IEEE}
}

@inproceedings{gatys2016image,
  title={Image style transfer using convolutional neural networks},
  author={Gatys, Leon A and Ecker, Alexander S and Bethge, Matthias},
  booktitle={Proceedings of the IEEE conference on computer vision and pattern recognition},
  pages={2414--2423},
  year={2016}
}

@inproceedings{zarei2026slideredit,
  title={Slideredit: Continuous image editing with fine-grained instruction control},
  author={Zarei, Arman and Basu, Samyadeep and Pournemat, Mobina and Nag, Sayan and Rossi, Ryan A and Feizi, Soheil},
  booktitle={Proceedings of the IEEE/CVF Conference on Computer Vision and Pattern Recognition},
  pages={14430--14439},
  year={2026}
}

@inproceedings{zhang2018unreasonable,
  title={The unreasonable effectiveness of deep features as a perceptual metric},
  author={Zhang, Richard and Isola, Phillip and Efros, Alexei A and Shechtman, Eli and Wang, Oliver},
  booktitle={2018 IEEE/CVF conference on computer vision and pattern recognition},
  pages={586--595},
  year={2018},
  organization={IEEE}
}

@inproceedings{wang2026tpips,
      title={The Many Senses of Visual Similarity: A Text-Prompted Image Perceptual Metric},
      author={Wang, Sheng-Yu and Nitzan, Yotam and Hertzmann, Aaron and Zhu, Jun-Yan and Shechtman, Eli and Efros, Alexei A. and Zhang, Richard},
      booktitle={Advances in Neural Information Processing Systems (NeurIPS)},
      year={2026}
}

@article{stein2023exposing,
  title={Exposing flaws of generative model evaluation metrics and their unfair treatment of diffusion models},
  author={Stein, George and Cresswell, Jesse and Hosseinzadeh, Rasa and Sui, Yi and Ross, Brendan and Villecroze, Valentin and Liu, Zhaoyan and Caterini, Anthony L and Taylor, Eric and Loaiza-Ganem, Gabriel},
  journal={Advances in Neural Information Processing Systems},
  volume={36},
  pages={3732--3784},
  year={2023}
}

@article{mittal2012making,
  title={Making a “completely blind” image quality analyzer},
  author={Mittal, Anish and Soundararajan, Rajiv and Bovik, Alan C},
  journal={IEEE Signal processing letters},
  volume={20},
  number={3},
  pages={209--212},
  year={2012},
  publisher={IEEE}
}

@article{wu2025qwen,
  title={Qwen-image technical report},
  author={Wu, Chenfei and Li, Jiahao and Zhou, Jingren and Lin, Junyang and Gao, Kaiyuan and Yan, Kun and Yin, Sheng-ming and Bai, Shuai and Xu, Xiao and Chen, Yilei and others},
  journal={arXiv preprint arXiv:2508.02324},
  year={2025}
}

@inproceedings{peebles2023scalable,
  title={Scalable diffusion models with transformers},
  author={Peebles, William and Xie, Saining},
  booktitle={2023 IEEE/CVF International Conference on Computer Vision (ICCV)},
  pages={4172--4182},
  year={2023},
  organization={IEEE}
}

@inproceedings{bińkowski2018kid,
title={Demystifying {MMD} {GAN}s},
author={Mikołaj Bińkowski and Dougal J. Sutherland and Michael Arbel and Arthur Gretton},
booktitle={International Conference on Learning Representations},
year={2018},
url={https://openreview.net/forum?id=r1lUOzWCW},
}

@article{yang2025qwen3,
  title={Qwen3-vl technical report},
  author={Bai, Shuai and Cai, Yuxuan and Chen, Ruizhe and Chen, Keqin and Chen, Xionghui and Cheng, Zesen and Deng, Lianghao and Ding, Wei and Gao, Chang and Ge, Chunjiang and others},
  journal={arXiv preprint arXiv:2511.21631},
  year={2025}
}

@article{vinker2023concept,
  title={Concept decomposition for visual exploration and inspiration},
  author={Vinker, Yael and Voynov, Andrey and Cohen-Or, Daniel and Shamir, Ariel},
  journal={ACM Transactions on Graphics (TOG)},
  volume={42},
  number={6},
  pages={1--13},
  year={2023},
  publisher={ACM, New York, NY, USA}
}

@inproceedings{goldberg2026inspiration,
  title={Inspiration seeds: Learning non-literal visual combinations for generative exploration},
  author={Goldberg, Kfir and Richardson, Elad and Vinker, Yael},
  booktitle={Proceedings of the Special Interest Group on Computer Graphics and Interactive Techniques Conference Conference Papers},
  pages={1--12},
  year={2026}
}

@inproceedings{richardson2025pops,
  title={{pOps}: Photo-inspired diffusion operators},
  author={Richardson, Elad and Alaluf, Yuval and Mahdavi-Amiri, Ali and Cohen-Or, Daniel},
  booktitle={Proceedings of the Special Interest Group on Computer Graphics and Interactive Techniques Conference Conference Papers},
  pages={1--12},
  year={2025}
}

@inproceedings{dorfman2025ip,
  title={{IP}-composer: Semantic composition of visual concepts},
  author={Dorfman, Sara and Cohen-Bar, Dana and Gal, Rinon and Cohen-Or, Daniel},
  booktitle={Proceedings of the Special Interest Group on Computer Graphics and Interactive Techniques Conference Conference Papers},
  pages={1--11},
  year={2025}
}

@inproceedings{chung2024style,
  title={Style injection in diffusion: A training-free approach for adapting large-scale diffusion models for style transfer},
  author={Chung, Jiwoo and Hyun, Sangeek and Heo, Jae-Pil},
  booktitle={2024 IEEE/CVF Conference on Computer Vision and Pattern Recognition (CVPR)},
  pages={8795--8805},
  year={2024},
  organization={IEEE}
}

@ARTICLE{Yi2025Diffusion,
  author={Huang, Yi and Huang, Jiancheng and Liu, Yifan and Yan, Mingfu and Lv, Jiaxi and Liu, Jianzhuang and Xiong, Wei and Zhang, He and Cao, Liangliang and Chen, Shifeng},
  journal={IEEE Transactions on Pattern Analysis and Machine Intelligence}, 
  title={Diffusion Model-Based Image Editing: A Survey}, 
  year={2025},
  volume={47},
  number={6},
  pages={4409-4437}}

@misc{qwen38,
    title = {{Qwen3.8-Max}: A New Bar for Coding and Cowork},
    url = {https://qwen.ai/blog?id=qwen3.8},
    author = {{Qwen Team}},
    month = {August},
    year = {2026}
}

@inproceedings{
rissanen2023generative,
title={Generative Modelling with Inverse Heat Dissipation},
author={Severi Rissanen and Markus Heinonen and Arno Solin},
booktitle={The Eleventh International Conference on Learning Representations },
year={2023},
url={https://openreview.net/forum?id=4PJUBT9f2Ol}
}

@article{garibi2025tokenverse,
  title={Tokenverse: Versatile multi-concept personalization in token modulation space},
  author={Garibi, Daniel and Yadin, Shahar and Paiss, Roni and Tov, Omer and Zada, Shiran and Ephrat, Ariel and Michaeli, Tomer and Mosseri, Inbar and Dekel, Tali},
  journal={ACM Transactions On Graphics (TOG)},
  volume={44},
  number={4},
  pages={1--11},
  year={2025},
  publisher={ACM, New York, NY, USA}
}

@article{koho2019fourier,
  title={Fourier ring correlation simplifies image restoration in fluorescence microscopy},
  author={Koho, Sami and Tortarolo, Giorgio and Castello, Marco and Deguchi, Takahiro and Diaspro, Alberto and Vicidomini, Giuseppe},
  journal={Nature communications},
  volume={10},
  number={1},
  pages={3103},
  year={2019},
  publisher={Nature Publishing Group UK, London}
}

@article{laparra2016perceptual,
  title={Perceptual image quality assessment using a normalized Laplacian pyramid},
  author={Laparra, Valero and Ball{\'e}, Johannes and Berardino, Alexander and Simoncelli, Eero P},
  journal={Electronic Imaging},
  volume={28},
  pages={1--6},
  year={2016},
  publisher={Society for Imaging Science and Technology}
}

@inproceedings{yang2020fda,
  title={{FDA}: Fourier domain adaptation for semantic segmentation},
  author={Yang, Yanchao and Soatto, Stefano},
  booktitle={2020 IEEE/CVF Conference on Computer Vision and Pattern Recognition (CVPR)},
  pages={4084--4094},
  year={2020},
  organization={IEEE}
}

@inproceedings{lai2026toward,
  title={Toward diffusible high-dimensional latent spaces: A frequency perspective},
  author={Lai, Bolin and Wang, Xudong and Rambhatla, Saketh and Rehg, James M and Kira, Zsolt and Girdhar, Rohit and Misra, Ishan},
  booktitle={Proceedings of the IEEE/CVF Conference on Computer Vision and Pattern Recognition},
  pages={43450--43460},
  year={2026}
}

@article{
oquab2024dinov,
title={{DINO}v2: Learning Robust Visual Features without Supervision},
author={Maxime Oquab and Timoth{\'e}e Darcet and Th{\'e}o Moutakanni and Huy V. Vo and Marc Szafraniec and Vasil Khalidov and Pierre Fernandez and Daniel HAZIZA and Francisco Massa and Alaaeldin El-Nouby and Mido Assran and Nicolas Ballas and Wojciech Galuba and Russell Howes and Po-Yao Huang and Shang-Wen Li and Ishan Misra and Michael Rabbat and Vasu Sharma and Gabriel Synnaeve and Hu Xu and Herve Jegou and Julien Mairal and Patrick Labatut and Armand Joulin and Piotr Bojanowski},
journal={Transactions on Machine Learning Research},
issn={2835-8856},
year={2024},
url={https://openreview.net/forum?id=a68SUt6zFt},
note={Featured Certification}
}

@inproceedings{caron2021emerging,
  title={Emerging properties in self-supervised vision transformers},
  author={Caron, Mathilde and Touvron, Hugo and Misra, Ishan and J{\'e}gou, Herv{\'e} and Mairal, Julien and Bojanowski, Piotr and Joulin, Armand},
  booktitle={2021 IEEE/CVF international conference on computer vision (ICCV)},
  pages={9630--9640},
  year={2021},
  organization={IEEE}
}

@inproceedings{alimohammadi2025cora,
  title={Cora: Correspondence-aware image editing using few step diffusion},
  author={Alimohammadi, Amirhossein and Mikaeili, Aryan and Nag, Sauradip and Hassanpour, Negar and Tagliasacchi, Andrea and Mahdavi-Amiri, Ali},
  booktitle={Proceedings of the Special Interest Group on Computer Graphics and Interactive Techniques Conference Conference Papers},
  pages={1--11},
  year={2025}
}
